\documentclass[11pt,a4paper]{article}
\usepackage[margin=25mm,top=23mm,bottom=24mm]{geometry}
\usepackage[T1]{fontenc}
\usepackage{indentfirst}
\usepackage{amsmath,amssymb,newtxtext,newtxmath,graphicx,algpseudocode,array,booktabs,microtype,caption,tikz}
\usetikzlibrary{arrows.meta,positioning,calc}
\definecolor{sea}{HTML}{086C65}
\definecolor{ink}{HTML}{213750}
\usepackage[colorlinks,allcolors=sea]{hyperref}
\newcommand{\R}{\mathbb R}
\newcommand{\norm}[1]{\left\lVert #1\right\rVert}
\newcommand{\clip}{\operatorname{clip}}

\title{\vspace{-15mm}\color{ink}\bfseries Which Parts of a Dance Must Change?\\[3pt]
\Large Event-Preserving Whole-Body Control for Humanoid Dancing}
\author{\normalsize Zheng Pan, Peilin Li, Xinxiang Huang, Hao Sun, Yan Ma, Liang Yu\textsuperscript{*}, Liang He\textsuperscript{*}}
\hypersetup{pdfauthor={Zheng Pan, Peilin Li, Xinxiang Huang, Hao Sun, Yan Ma, Liang Yu, Liang He}}
\date{}
\begin{document}
\maketitle
\begingroup
\renewcommand{\thefootnote}{\fnsymbol{footnote}}
\footnotetext[1]{Corresponding authors\quad Liang Yu (\href{mailto:Liang.yu@nwpu.edu.cn}{Liang.yu@nwpu.edu.cn}) and Liang He (\href{mailto:2021050018@nwpu.edu.cn}{2021050018@nwpu.edu.cn}).}
\endgroup
\vspace{-8mm}
\begin{abstract}
A humanoid may complete a dance without performing its intended jump, or finish a turn and lose balance on the next step. We investigate how the choice of contact forces and local changes to a reference motion affect both event fidelity and balance. A centroidal model predictive controller and an inverse-dynamics whole-body controller executed nine individually prepared dances in torque-driven simulation. All nine ended in a stable hold under nominal conditions. With identical forefoot motion objectives, the robot completed the dance only when forces were restricted to the two front endpoints. During planned stance, a margin incorporating future support correctly ranked 56 of 63 matched pairs of disturbance directions by eventual settling, compared with 48 for instantaneous clearance. Both ranked 62 of 70 pairs correctly for local recovery. In one dance, four of seven corrections sufficed for nominal settling, yet removing the other three led to eight additional failures under disturbance. In another, local changes in timing and posture restored a 270\,ms single-leg jump. With a 2\,ms torque delay, the robot settled in only two of four dances tested. These findings distinguish event fidelity from balance over the remaining motion.

\end{abstract}
\setlength{\abovedisplayskip}{7pt plus 2pt minus 2pt}
\setlength{\belowdisplayskip}{7pt plus 2pt minus 2pt}

\begin{figure}[ht]
  \centering
  \includegraphics[width=\linewidth]{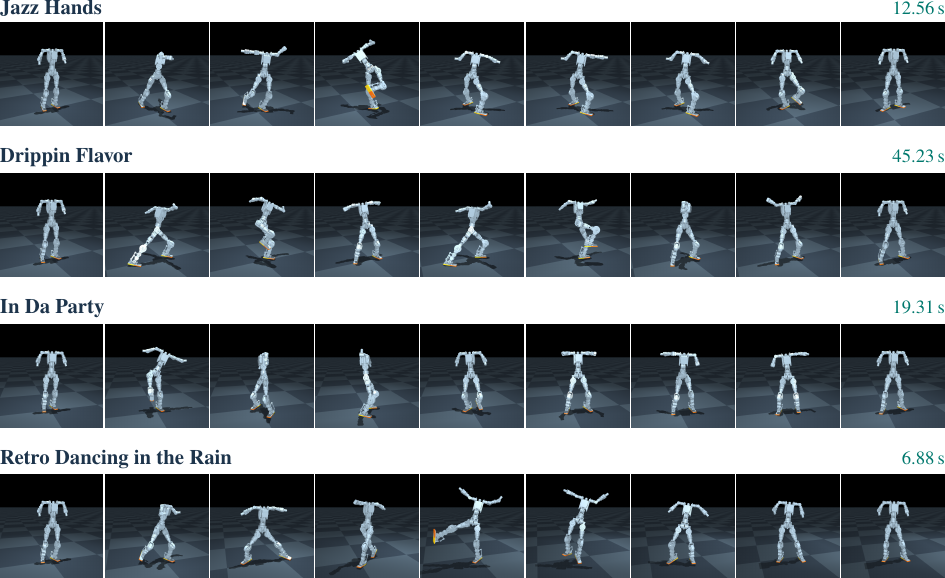}
  \caption{Four dance clips in closed-loop simulation. Each row shows the opening and final poses and seven intermediate poses selected to illustrate changes in posture. Frames are chronological and unevenly spaced. Times refer to robot execution after retargeting and temporal scaling, excluding the terminal hold.}
  \label{fig:frames}
\end{figure}

\section{Introduction}
At the onset of a turn, nearly identical joint angles can conceal large differences in the load under the heel. Once the heel rises, a humanoid must complete the turn using the forces available at the forefoot. Which features of the dance must the robot preserve, and which can it change to remain in balance?

The four motions in Figure~\ref{fig:frames} illustrate how the answer depends on the sequence of contacts. In \emph{Jazz Hands}, the location of the load under one foot matters throughout a turn. In \emph{Drippin Flavor}, the body must begin to shift before the heel rises. A change of support in \emph{In Da Party} can affect balance several steps later. In \emph{Retro Dancing in the Rain}, a brief loss of contact marks the difference between a step and a jump. The robot can arrive at the final pose in either case.

Task-oriented whole-body control allows the limbs to accommodate a balance requirement while the robot pursues a specified motion~\cite{khatib}. In dance, the means of balancing can themselves form part of the task. A second foot placed on the ground can arrest a fall, yet it changes a single-leg takeoff. Similarly, shifting the center of mass towards an impending support can preserve the next step at the expense of a temporary deviation from the recorded posture. A measure of joint tracking alone gives no indication of the relative importance of these two changes.

Predictive controllers can coordinate toe support, jumping and landing in sequences of key poses~\cite{tazaki2} and sustain a choreographed performance on physical robots~\cite{zhang}. Learned controllers can transfer highly dynamic skills to hardware~\cite{asap} and compose those skills in response to new goals~\cite{beyond}. Given a particular performance, a complementary question is how to determine which departures from the demonstration enabled the robot to complete it. Answering this question requires an account of the forces that produced the observed motion and a comparison with executions in which the robot had different choices.

We describe a dance as a sequence of whole-body tasks with contact events defined over intervals. An event specifies an observable property of the motion, such as the foot that supplies the takeoff impulse or the interval during which the heel remains unloaded. Its duration need not coincide with the time over which the controller must act. The lateral velocity at heel lift reflects forces exerted during the preceding double support. Conversely, the momentum acquired in a turn can affect balance well after the foot has reached the prescribed orientation. This separation in time motivates evaluating an event both at the instant it occurs and through the movements that follow.

We combine centroidal model predictive control (MPC) and inverse-dynamics whole-body control (WBC) to study which changes to a reference motion preserve contact events and balance across nine simulated dances. Our three contributions are as follows.
\begin{enumerate}
\item We isolate the effect of admissible force locations during a forefoot turn by varying the force vertices independently of the prescribed foot accelerations. This comparison distinguishes the effect of excluding heel support from that of allowing load transfer across the forefoot.

\item We derive a directional balance margin for a prescribed sequence of supports interrupted by flight. We test its ability to rank disturbances separately for short-term recovery and for balance at the end of the dance.

\item We quantify the dependence of a dance on local reference changes. For a sequence of support transfers, we identify the smallest feasible subsets of a given correction plan and test one under disturbance. For a single-leg jump, we fit the flight duration to the vertical trajectory while preserving the overall duration of the dance.
\end{enumerate}

\clearpage\section{Related work}
\subsection{From task priorities to torque-controlled humanoids}
Operational-space control expresses motion and force objectives at the point of interaction~\cite{op}. On a floating-base robot, a hand or foot task also depends on the contacts through which the robot can exert forces on its surroundings. Sentis and Khatib~\cite{sentis} organized whole-body objectives by priority. Khatib et al.~\cite{khatib} developed the distinction between task, posture and internal forces under multiple constraints, including point and line contacts.

Momentum control provided a way to coordinate the limbs through their effect on the whole body~\cite{resolved,orin}. Rigid contacts and unilateral constraints can be included in the motion computation~\cite{saab}, with hierarchical quadratic programming enforcing priorities among competing tasks~\cite{hq}. Herzog et al.~\cite{herzog} demonstrated momentum feedback within hierarchical inverse dynamics on a torque-controlled humanoid. The Atlas system integrated optimization with state estimation, locomotion planning and feedback~\cite{atlas}. These formulations distinguish the priority assigned to a motion task from the constraints that determine which contact wrenches can realize it.

\subsection{Predicting balance as support changes}
Preview control of the zero-moment point anticipates future steps~\cite{preview}. Predictive walking control can use this preview to adapt to disturbances~\cite{wieber}. At the planning level, combining centroidal dynamics with full kinematics connects feasible changes in momentum to the limb configurations needed to realize them~\cite{dai}. The support itself depends on the force model. Friction limits restrict the support area~\cite{zmp}, and a rectangular contact couples yaw moment to friction and pressure location~\cite{cone}. Garcia et al.~\cite{line} incorporated line feet into centroidal predictive control.

Variable-height capturability provides a framework for studying recovery with vertical motion~\cite{capture}. Mesesan et al.~\cite{flightdcm} used the three-dimensional divergent component of motion to plan walking, running and jumping through stance and flight. In a choreographed sequence, the next foothold may be prescribed even when the current support is lost. This raises a question about capturability under a fixed sequence of future contacts, especially during flight when there is no instantaneous support polygon.

\subsection{Learning whole-body motion from examples}
In physics-based animation, DeepMimic combined reinforcement learning with tracking a time-indexed example~\cite{deep}. Adversarial motion priors allowed a character to reproduce stylistic features of a collection of motions while pursuing another task~\cite{amp}. Perpetual Humanoid Control extended motion imitation to large collections and recovery from falls~\cite{phc}. For dance, the distinction between style and time-indexed imitation matters because a stylistically consistent step can occur on a different beat.

On physical humanoids, H2O used simulation to filter retargeted motions for teleoperation~\cite{h2o}, and HumanPlus used whole-body shadowing to acquire demonstrations for imitation~\cite{humanplus}. HOVER addressed the different command interfaces required for whole-body tasks~\cite{hover}. Retargeting itself affects which motions a tracker can execute~\cite{gmr}.

ASAP~\cite{asap} fits a residual action model to robot experience and uses it to fine-tune tracking policies in simulation. BeyondMimic~\cite{beyond} trains trackers with a common configuration and uses guided latent diffusion to compose skills for new objectives. SuperMimic~\cite{super} learns a differentiable dynamics model shared across motions and trains a tracking policy by differentiating through short predicted trajectories. For a comparison across tracking objectives, an event such as single-leg takeoff can be defined independently of the training reward by measuring the impulse supplied by each foot.

\subsection{Dance generation and timing}
Nakaoka et al.~\cite{nakaoka} extracted leg tasks from human dance and regenerated the lower-body motion for a biped. Tazaki~\cite{tazaki,tazaki2} combined predictions at different model fidelities to generate motion from key poses, including toe support and jumps. Zhang et al.~\cite{zhang} combined motion capture, retargeting, trajectory optimization and predictive foot placement in a four-robot performance. Sun et al.~\cite{sun} used learned residual actions for long-horizon tracking.

Physics-based retiming provides a way to preserve a spatial path while changing its timing to satisfy dynamic constraints~\cite{retime}. In dance, a local change of duration must also respect the timing of later movements. Shortening a jump, for example, leaves time that must be distributed between takeoff preparation, landing and the transition to the next step.

\section{Methods}\label{sec:methods}
\begin{figure}[ht]
\centering
\includegraphics[width=\linewidth]{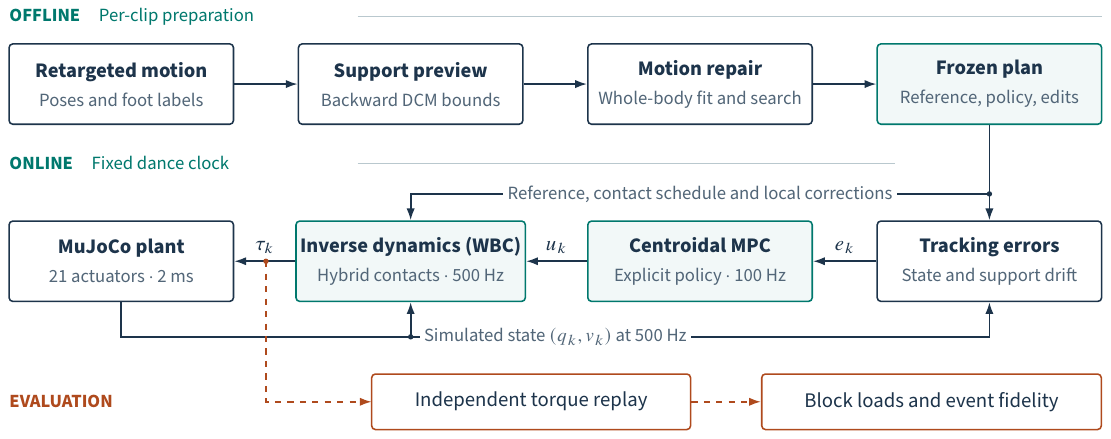}
\caption{The upper row shows offline preparation. During execution, the MPC maps the tracking error $e_k$ to a correction $u_k$ every five WBC cycles. The WBC combines the most recent correction with current state feedback. The ground reactions used for evaluation do not enter either feedback loop.}
\label{fig:scheme}
\end{figure}

Figure~\ref{fig:scheme} shows how offline preparation and feedback interact. The offline search evaluates candidate references with the same MPC and WBC used for execution. Once a plan is selected, its correction schedule is fixed, but the contact forces and joint torques are recomputed from the evolving state.

\subsection{Task formulation}\label{sec:input}

Given a sequence of reference poses and support labels $(q_k^0,S_k^0)$, we seek joint torques that preserve the specified contact events and allow the robot to complete the dance and settle. At each sample $k$, $S_k^0$ specifies the intended support region of each foot. Section~\ref{sec:preprocessing} describes how we obtain these inputs from human motion.

YM-E has a floating base and 21 actuated joints. Each foot comprises two rigid sole blocks in a common frame, with no actuated toe joint. The configuration $q$ consists of the base position, a unit quaternion and the joint angles $\theta$. The generalized velocity $v\in\R^{27}$ includes six base components. We compute the center of mass (CoM) from the full robot model. Table~\ref{tab:notation} summarizes the notation.
\begin{table}[ht]
\centering\small
\caption{Notation. Unless indicated otherwise, positions and forces are expressed in the world frame. A dot denotes a time derivative and a superscript $*$ a selected target.}
\label{tab:notation}
\begin{tabular*}{\linewidth}{@{\extracolsep{\fill}}lll@{}}
\toprule
Symbol & Meaning & Unit or domain\\
\midrule
$k,h,T$ & Sample index, reference step, control step & integer, $1/120$ s, 2 ms\\
$q,v,\theta$ & Configuration, generalized velocity, joint angles & $\R^{28},\R^{27},\R^{21}$\\
$S^0,S^c,S^f$ & Input, controller and load-derived foot labels & per foot and sample\\
$D(A,B),E_G(W)$ & Label disagreement, joint RMS over window $W$ & fraction, rad\\
$I,r_i,f_i$ & Active vertices, vertex location, vertex force & set, m, N\\
$F,M_o,\mu$ & Resultant force, moment about $o$, friction parameter & N, Nm, dimensionless\\
$c,z,p,d$ & Horizontal CoM, height, CoP, effective pivot offset & m\\
$\ell,g,\lambda$ & Specific angular momentum, gravity, pendulum coefficient & m$^2$/s, m/s$^2$, s$^{-2}$\\
$u,H_k,B_k$ & Unit direction, pivot bound, backward DCM bound & unit vector, m, m\\
$\beta_k,a_k,\xi_k,m_k$ & DCM time scale, discount, DCM, directional margin & s, dimensionless, m, m\\
$U_i,w_i$ in (\ref{eq:edits}) & Local correction and binary inclusion variable & mixed, $\{0,1\}$\\
$s,\delta a,\delta p$ & Landing, acceleration and CoP corrections & m, m/s$^2$, m\\
$M,J_i,\tau$ & Inertia matrix, vertex Jacobian, motor torques & 27 by 27, 3 by 27, Nm\\
$T_f,T_*,\sigma$ & Flight duration, fitted duration, normalized phase & s, s, $[0,1]$\\
\bottomrule
\end{tabular*}
\end{table}

\paragraph{Contact events and posture.}
We specify a contact event over a time interval by the regions of the feet that carry load, the order of contact transitions and, for a jump, the duration and height of flight.

Let $S^c$ denote the contact code used by the controller, and $S^f$ the code inferred from simulated loads. When the controller selects a single corner, the label continues to denote the region containing that corner. With rear and fore vertical forces $F_r,F_f$, define
\begin{equation}
 S^f=(\mathbf 1[F_r>\eta],\mathbf 1[F_f>\eta]),\qquad
 D(A,B)=\frac{1}{2K}\sum_{k=1}^K\sum_{s\in\{L,R\}}\mathbf 1[A_{ks}\ne B_{ks}].
 \label{eq:codes}
\end{equation}

Each label is represented by two indicators for rear and front support. The default threshold is $\eta=15$\,N per block. $D(S^0,S^c)$ measures a change of plan. $D(S^c,S^f)$ measures disagreement between the selected and realized support. The discrepancy $D(S^0,S^f)$ compares the realized support directly with the input.

For example, exclusive left forefoot loading requires $(S_L^f,S_R^f)=((0,1),(0,0))$. For a joint group $G$ and a time window $W$, posture error is
\begin{equation}
 E_G(W)=\left(\frac{\sum_{k\in W}\sum_{i\in G}
 (\theta_{ki}-\theta^0_i(t_k))^2}{|W||G|}\right)^{1/2}.
\end{equation}

Comparison at the same clock time penalizes phase changes.

\paragraph{Control architecture.}
Appendix~\ref{app:method} gives the numerical parameters and update equations.

\par\noindent\begin{minipage}{\linewidth}
\fontsize{9.5}{11}\selectfont\setlength{\parskip}{0pt}
\noindent\textbf{Whole-body control and evaluation of contact events}\par
\vspace{2pt}\hrule\vspace{4pt}
\begin{algorithmic}[1]
\Require Retargeted poses $q^0$, foot labels $S^0$, clip clock and event windows
\Ensure Joint torques, realized support events and settling outcome
\Statex \textcolor{sea}{\textbf{Offline preparation}}
\State Fit joint-limited poses and build support vertices from the foot labels.
\State Propagate directional bounds backward through support and flight.
\State Refine the whole-body reference and smooth the terminal stance.
\State Compute the explicit centroidal feedback laws for the fixed schedule.
\State Evaluate local edits in closed loop and retain the selected correction table.
\State Fix the reference, feedback laws, gains and corrections for the trial.
\Statex \textcolor{sea}{\textbf{Closed-loop execution}}
\For{each $2$ ms control interval $k$}
    \State Read simulated $(q_k,v_k)$ and the scheduled reference and edits.
    \State Select force vertices, update support drift and form tracking errors.
    \If{$k\bmod 5=0$}
        \State Select the feasible minimum-cost candidate per axis (up to 27).
        \State Update acceleration, pressure and landing corrections.
    \EndIf
    \State Filter the landing shift in single support, reset in double support, hold in flight.
    \State Solve the inverse-dynamics QP for generalized accelerations and vertex forces.
    \State Recover actuator torques $\tau_k$ and advance the plant using torques alone.
\EndFor
\Statex \textcolor{sea}{\textbf{Independent evaluation}}
\State Evaluate completion and settling over the subsequent $1$ s hold.
\State For nominal and turn comparisons, reapply the torques and verify the trajectory.
\State Evaluate event fidelity from sole loads and kinematics, and compute posture error.
\end{algorithmic}
\hrule

\end{minipage}\par

\subsection{Admissible contact forces and moments}\label{sec:wrenches}

The sole vertices are $(\pm0.11135357,\pm0.035,0)$\,m in the foot frame. We transform them into world positions $r_i$ before selecting the active set $I$. The wrench about $o$ is
\begin{equation}
 \begin{bmatrix} F\\M_o\end{bmatrix}=
 \sum_{i\in I}\begin{bmatrix} I_3\\{[r_i-o]_\times}\end{bmatrix}f_i,\qquad
 f_{iz}\ge0,\qquad \max(|f_{ix}|,|f_{iy}|)\le\mu f_{iz}.
 \label{eq:force}
\end{equation}
\begin{figure}[ht]
\centering
\includegraphics[width=.95\linewidth]{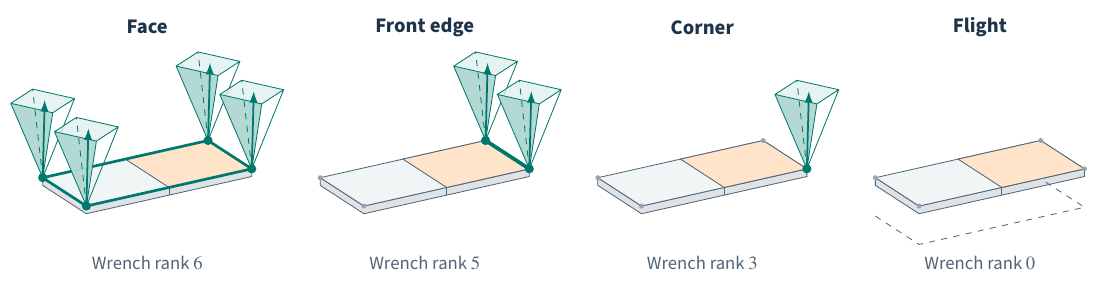}\\[5pt]
\includegraphics[width=.92\linewidth]{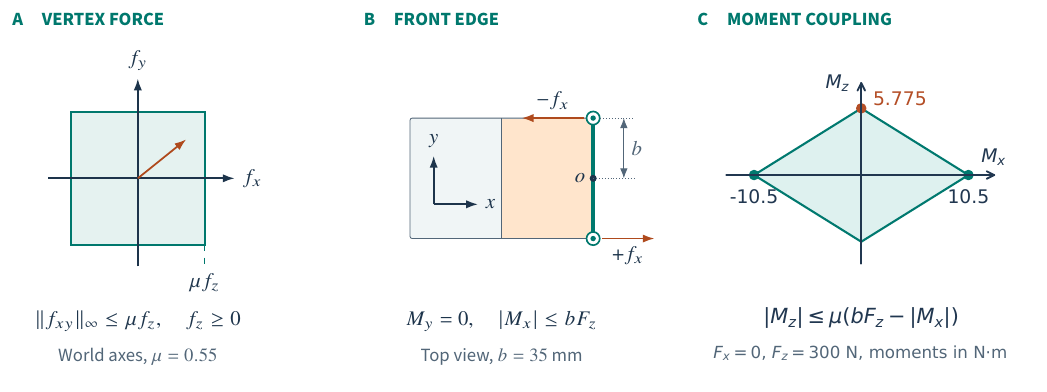}
\caption{From contact geometry to moment limits. Top, the selected force vertices determine the span of the wrench map for one foot. Bottom, a horizontal slice through the world-axis friction pyramid, tangential forces on the front edge and the resulting trade-off between roll and yaw moments at fixed normal load.}
\label{fig:cone}
\end{figure}

The controller uses a world-aligned square pyramid with $\mu=0.55$.

The simulated sole friction coefficient is 0.8. Four corners, two endpoints, one corner and no support give wrench-map ranks 6, 5, 3 and 0. These ranks describe linear spans. The inequalities further restrict load allocation (Figure~\ref{fig:cone}).

For a horizontal edge parallel to the world $y$ axis, take its midpoint as $o$ and its half-width as $b$. The edge can resist yaw even though $M_y=0$.

Eliminating the endpoint forces (Appendix~\ref{app:edge}) gives
\begin{equation}
 |bF_x-M_z|\le\mu(bF_z+M_x),\qquad
 |bF_x+M_z|\le\mu(bF_z-M_x).
\end{equation}

For $b=35$\,mm, at 300\,N with $F_x=M_x=0$, the yaw limit is 5.775\,Nm. Moving all load to one endpoint exhausts this yaw capacity at $F_x=0$.

The bound above applies when the edge is parallel to the world $y$ axis. As the foot turns, we impose (\ref{eq:force}) at the rotated vertices in the fixed world axes.

\subsection{Balance margins under changing support}\label{sec:balance}

Write $c$ for horizontal CoM position, $z$ for its height and $\ell$ for angular momentum about the CoM divided by mass. For prescribed $z,\ddot z,\dot\ell$ and a planar center of pressure (CoP) $p$, the horizontal moment equation gives
\begin{equation}
 \ddot c=\lambda(c-p-d),\quad
 \lambda=(g+\ddot z)/z,\quad d=(\dot\ell_y,-\dot\ell_x)^\top/(g+\ddot z).
\end{equation}

This relation requires positive normal load. During flight we set $\ddot c=0$ and omit the pressure point. For a unit direction $u$ the largest projected effective pivot during support is
$H_k(u)=\max_{i\in I_k} u^\top r_{i,xy}+u^\top d_k$.

We sample 32 uniformly spaced directions. At the final supported frame we impose the continuous-time terminal condition $\beta_N=1/\sqrt{\lambda_N}$ and $B_N=H_N$.

With $h=1/120$\,s, the backward recursion is
\begin{align}
 t_k&=h+\beta_{k+1},\quad a_k=(1+h\lambda_k t_k)^{-1},\quad \beta_k=a_k t_k,\\
 B_k(u)&=(1-a_k)H_k(u)+a_kB_{k+1}(u),\\
 \xi_k&=c_k+\beta_k\dot c_k,\qquad
 m_k=\min_u\{B_k(u)-u^\top\xi_k\}.\label{eq:margin}
\end{align}

In flight $a_k=1$ and $B_k=B_{k+1}$.

Appendix~\ref{app:rec} derives the recursion. The divergent component of motion (DCM) $\xi_k$ depends on the time remaining until support returns. A negative $m_k$ excludes the state under the reduced model and terminal condition. A positive value only passes the sampled half-plane tests. The construction omits tangential force bounds, limb reach and torque saturation.

To prepare a transfer, we initially scale the smoothed $\dot\ell$ by 0.45. The chosen $p_k$ mixes the projected pressure target and vertex mean in a 65:35 ratio. Replacing the directional maximum by this particular pivot gives
\begin{equation}
 \xi_k^*=(1-a_k)(p_k+d_k)+a_k\xi_{k+1}^*,\qquad
 c_k^*=\frac{\beta_k c_{k-1}^*+h\xi_k^*}{\beta_k+h}.
\end{equation}

The forward integration starts from zero horizontal velocity. Because $\xi_k^*$ depends on later pivots, a planned reduction in support can induce a weight transfer before heel lift. We recompute the centroidal quantities after fitting the trajectory. During the search for local corrections we translate the nominal bounds by the filtered displacement of the stance feet. A change in contact sequence would require recomputing the bounds. We therefore use violations of the translated bounds as a soft penalty.

\subsection{Reference adaptation}\label{sec:adapt}
\subsubsection{Continuous trajectory optimization}

Bounded inverse kinematics first fits the retargeted poses. During double support, a rapidly translating foot may be released. The standard planner limits continuous flight to 29 input samples and fills the remaining interval with adjacent support modes. Section~\ref{sec:retime} treats jumps that require a longer flight interval.

Using the horizontal CoM target from Section~\ref{sec:balance}, we solve a sequence of banded Gauss--Newton problems with knots at 30\,Hz,
\begin{equation}
  \min_{\Delta q}\sum_{k,r}\norm{e_{rk}+J_{rk}\Delta q}_{W_r}^2,\qquad
  \norm{a}_W^2=a^\top W a .
\end{equation}

The residuals penalize deviations in posture and foot location, temporal differences, stance slip, insufficient swing clearance, pressure outside a shrunken support region and errors in centroidal dynamics. We update rotations in the tangent space and clip joint angles after each iteration and after interpolation. A one-second static extension allows the final pose to be approached at low velocity. We blend the reoptimized terminal segment into the trajectory over the last 1.3\,s and remove the extension before execution.

\subsubsection{Selection of local corrections}

We parameterize additional corrections by piecewise constant inputs over 0.2\,s intervals. Each input specifies a three-dimensional CoM displacement, a planar landing displacement, a contact mode, a yaw-rate adjustment and changes to the stance weight and landing feedback gain. Zero input preserves the fitted reference and its feedback law. A beam search evaluates alternative sequences in closed-loop simulation. We exclude falls and excessive joint motion and rank the remaining sequences by tracking error, changes in support, terminal error and violations of the nominal support bounds. We chose the search intervals and number of attempts separately for each motion and removed corrections by testing their effect on the subsequent trajectory. The resulting inputs enter the controller at 10\,ms intervals.

To quantify how many of these interventions are necessary for a specified outcome, let $U_i$ denote the $B$ nonzero inputs and $\mathcal A$ a binary criterion on the resulting trajectory $\mathcal X$. The minimum number of retained intervals is

\begin{equation}
 b^*=\min_{w\in\{0,1\}^B}\sum_i w_i
 \quad\text{subject to}\quad \mathcal A\!\left(\mathcal X(\{w_i U_i\}_{i=1}^B)\right)=1 .
 \label{eq:edits}
\end{equation}

Each retained correction keeps its original time and amplitude. The minimum is therefore conditional on the candidate set and the choice of $\mathcal A$. For the subset experiment, $\mathcal A$ requires completion, settling and compliance with the joint thresholds in Section~\ref{sec:audit}. We assess contact events separately.

\subsubsection{Local retiming of flight}\label{sec:retime}
During flight, gravity fixes the vertical CoM acceleration at $-g$. A kinematic reference may therefore prescribe a flight duration incompatible with its vertical trajectory. We estimate a duration that best preserves the vertical trajectory at corresponding phases of the jump.

For takeoff and landing heights $z_0,z_1$ and normalized phase $\sigma\in[0,1]$, a ballistic path of duration $T_f$ satisfies
\begin{equation}
 z_{T_f}(\sigma)=z_0+(z_1-z_0)\sigma+\tfrac12 gT_f^2\sigma(1-\sigma).
\end{equation}

Define $p_i^z=g\sigma_i(1-\sigma_i)/2$ and $r_i^z=z_i-z_0-(z_1-z_0)\sigma_i$.

Least squares in $T_f^2\ge0$ gives
\begin{equation}
 T_*=\sqrt{\max\left(0,\frac{\sum_i p_i^z r_i^z}{\sum_i(p_i^z)^2}\right)} .
\end{equation}

The fitted duration $T_*$ provides a target for the local search. Dynamic feasibility still depends on the impulse the legs can produce before takeoff and the ability to absorb the landing. For the single-leg jump, we relaxed the standard flight-duration limit and varied local timing, posture, support and CoM targets while keeping the clip endpoints and feedback gains fixed. Appendix~\ref{app:jump} gives the search criteria and blending functions.

\subsection{Closed-loop whole-body control}\label{sec:feedback}
\subsubsection{Centroidal MPC and landing adjustment}\label{sec:mpc}

At 100\,Hz we solve a centroidal model predictive control (MPC) problem over fifteen 50\,ms intervals. For each horizontal axis the state $x=(e_c,e_v,e_\ell)$ comprises position, velocity and specific angular momentum errors, using $\ell_y$ for forward motion and $-\ell_x$ for lateral motion. Position error accounts for the block offset and 70\% of filtered stance drift. For next-step translation $s$, participation factor $\rho_j$ and corrections $(\delta a,\delta p)$, the block model is
\begin{equation}
 \dot e_c=e_v,\qquad \dot e_v=\delta a,\qquad
 \dot e_\ell=(g+\ddot z)(e_c-\delta p-\rho_j s)-z\delta a .
\end{equation}

Eliminating unconstrained future inputs from a quadratic tracking cost leaves
\begin{equation}
 \min_{-b_q\le y\le b_q}\ \tfrac12 y^\top H y+y^\top F_qx,
 \qquad y=(s,\delta a_0,\delta p_0)^\top .
\end{equation}

Each variable is either free or at one of its two bounds. Solving for the free variables in advance gives at most 27 affine control laws per axis. Only the first acceleration and pressure corrections and the shared landing shift are bounded. When the support polygon collapses to a line, the inscribed square used for the pressure correction has zero radius. The inverse-dynamics solver can still redistribute forces along that line.

The MPC may adjust the landing position during single support when at least 35\,ms of swing remain and the next support enters the horizon. The predictive component is bounded by 55\,mm. The combined target is
\begin{equation}
 s_{\rm cmd}=\clip\big(0.6(1+u_g)(e_c+\beta e_v)+u_{\rm land}+s,
 -0.12,0.12\big)\ \mathrm{m},
\end{equation}
where $u_g$ and $u_{\rm land}$ come from the correction table. A 54\,ms filter smooths this target in single support. The offset resets in double support and is held in flight. Contact timing remains fixed online.

\subsubsection{Inverse dynamics for whole-body control (WBC)}\label{sec:wbc}
At 500\,Hz the whole-body controller (WBC) combines the latest MPC command with the current posture, swing-foot error and active support vertices. Its inverse-dynamics quadratic program (QP) uses $X=(\dot v,\{f_i\}_{i\in I})$.

Let
$r=M(q)\dot v+h_b(q,v)-\tau_{\rm passive}-\sum_i J_i^\top f_i$.

Partitioning $r$ into floating and actuated rows gives the constrained problem
\begin{align}
 \min_X\quad &\tfrac12 X^\top H_0X+g_0^\top X+
 \tfrac12\sum_j \alpha_j\norm{A_jX-b_j}^2\\
 \text{subject to}\quad &r_{\rm base}=0,\qquad
 \tau_{\min}\le r_{\rm act}\le\tau_{\max},\qquad f_i\ \text{satisfies (\ref{eq:force})}.
\end{align}

Here $M$ is the generalized inertia, $h_b$ collects the bias terms, $J_i$ maps generalized velocity to vertex velocity, and $H_0,g_0$ describe the regularization. The positive weights $\alpha_j$ trade off soft tasks. The objective tracks posture, stance acceleration, swing clearance, CoM acceleration, momentum rate and pressure. In particular, the target horizontal force per unit mass is
\[
 \ddot c_{\rm ref}-100e_c-20e_v+0.3\delta a_0-40\clip(e_c+\beta e_v,-0.06,0.06).
\]

Stance damping and height recovery are soft tasks. In flight no contact force is available. With both soles flat there are 51 variables. The simulator receives the actuator torques $\tau=r_{\rm act}$ and determines ground reactions from the resulting motion. A vertex can consequently carry a predicted force while its sole block remains above the ground. Appendix~\ref{app:wbc} specifies the feedback gains, objective weights and actuator limits.

\subsection{Implementation details for motion retargeting and preprocessing}\label{sec:preprocessing}

We selected nine complete dance sequences from Bones Studio's Skeletal Everyday Embodiment Dataset (BONES-SEED)~\cite{bonesseed}. We configured NVIDIA's SOMA Retargeter~\cite{somaret} for YM-E to map the motion of the SOMA uniform skeleton to the floating base and the 21 joint angles.

At the original sampling rate of 120\,Hz, we applied a fourth-order Butterworth filter with a 3\,Hz cutoff to the eight shoulder and elbow angles, filtering forward and backward. For six sequences, including all four in Figure~\ref{fig:frames}, we adjusted whole-body timing to limit peak reference speeds and accelerations of these joints to 9\,rad/s and 80\,rad/s$^2$, respectively. We resampled the motion at 120\,Hz using cubic splines for the filtered angles, spherical interpolation for the base orientation and linear interpolation for the remaining coordinates. The resulting poses $q_k^0$ define the reference timeline for event evaluation.

To assign the initial support labels $S_k^0$, we inferred support from relative sole height and distinguished heel, forefoot and full support from foot inclination. We manually reviewed candidate flight intervals, including the single-leg jump in \emph{Retro Dancing in the Rain}. Appendix~\ref{app:clips} gives the recording identifiers, reference lengths and annotation thresholds.

\section{Experimental design}\label{sec:design}
\subsection{Simulation conditions and motion selection}\label{sec:nominal}

We simulated YM-E on level ground in MuJoCo 3.8.1. The following protocol applies to the main experiments in Sections~\ref{sec:performance}--\ref{sec:robust}. All nine dances shared the same dynamics, baseline feedback gains and solver settings. Each simulation began at the initial pose of its reference and proceeded without a state reset or external stabilization of the base. Feedback used the simulated configuration and velocity directly. The simulated sampling intervals provide no bound on computation time.

The three groups in Table~\ref{tab:clips} reflect the role of the motions in designing the controller. We used the first four to develop the method, the next two to check that changes preserved performance on previously studied motions, and the last three after choosing the feedback parameters. Difficulties in stopping at the final pose motivated the terminal smoothing applied to all nine motions. All nine motions underwent individual offline preparation, including those introduced after gain selection.

We selected four motions to examine distinct demands on balance. \emph{Jazz Hands} had the highest peak base yaw rate after Gaussian smoothing of unwrapped yaw ($\sigma=20$\,ms, $392^\circ$/s), \emph{Drippin Flavor} the longest duration and the single-leg version of \emph{Retro Dancing in the Rain} a sustained flight phase. \emph{In Da Party} allowed a paired comparison of two plans that both settled under nominal conditions. The disturbance tests used the single-leg jump and the seven-block plan. The nine nominal trials in Table~\ref{tab:clips} used the standard jump and the same seven-block plan. Three of the four dances contributed to controller design. Within each plan we held the reference, corrections, MPC policy and WBC gains fixed.

\subsection{Measures of event fidelity and balance}\label{sec:audit}
Table~\ref{tab:events} specifies the windows over which we evaluated the contact events defined in Section~\ref{sec:input}.

For each sole block, we sum the vertical components of its simulated ground reactions in world coordinates. The controller has no access to these forces or the collision indicators. For the nominal motions and the force-location comparison in \emph{Jazz Hands}, we reapplied the computed torques from the same initial state in a separate simulation. We verified agreement of the generalized positions at every control interval to within $10^{-7}$ before evaluating (\ref{eq:codes}) over the dance.

In the disturbance experiments we measured loads during the perturbed motion. The reference for each foot was its load in the undisturbed execution of the same plan at the same time. We scored events only for complete half-open windows. For the force-location comparison, we also report the duration and measurements of partially observed turns.

\begin{table}[ht]
\centering\small
\caption{Event windows in the full-length simulations. Exclusive left forefoot loading requires all three other blocks to remain at or below 15\,N at that sample.}
\label{tab:events}
\begin{tabular}{@{}l>{\raggedright\arraybackslash}p{.25\linewidth}>{\raggedright\arraybackslash}p{.49\linewidth}@{}}
\toprule
Clip & Window & Physical measurements\\
\midrule
Jazz & 3.430--4.300\,s & Exclusive left forefoot duration, unwrapped foot yaw range and diagonal of the planar bounding box of the front-edge midpoint.\\
Drippin & 300\,ms from each of frames 3130 and 3446 at 120\,Hz & Exclusive left forefoot duration in each transfer. Both windows must be observed.\\
Retro & 3.200--4.200\,s & Longest run with positive clearance of both soles and no ground contact, CoM rise from lift-off and first landing foot.\\
Party & 4.600--6.600\,s & Changes in either foot's loaded/unloaded state after an 11-sample median filter. Simultaneous changes count once.\\
\bottomrule
\end{tabular}
\end{table}

For the single-leg Retro disturbance tests, the event requires 260--300\,ms of flight and an 8--12\,cm rise. In the last 100\,ms before lift-off the left front block must exceed 15\,N at least once and both right blocks must remain at or below 15\,N. At the first landing sample the summed left load must be positive and the right load zero. We measure peak landing force over the 200\,ms beginning at touchdown. We report the other clips' event measurements continuously, without imposing a common pass threshold.

We defined completion as reaching the last scheduled frame. Settling additionally required a base height of at least 0.34\,m, a tilt below $60^\circ$ and a final CoM speed below 0.20\,m/s. During a further 500 control intervals the base had to remain at or above the height threshold and the CoM speed had to fall below 0.07\,m/s by the end of the hold. We evaluated joint speeds against a limit of 30\,rad/s and excursions beyond the nominal joint ranges against a tolerance of $7^\circ$. A separate numerical criterion required a QP residual below $10^{-5}$ and a peak ratio of absolute torque to actuator limit no greater than 1.000001.

A local recovery required 1.25\,s of motion after the disturbance with base height above 0.34\,m, tilt below $60^\circ$ and a terminal relative DCM error below 0.12\,m.

\subsection{Controlled comparisons}\label{sec:comparisons}
\paragraph{Foot contact.}
During the 435 control intervals of the turn in \emph{Jazz Hands}, we prescribed the same acceleration tasks at both endpoints of the left front edge. We varied which vertices could exert forces in the equations for the dynamics, resultant wrench and pressure. All variants shared the same stance drift compensation, MPC policy, gains and collision model. The regularization weight per vertex was constant, so the number of available force variables could affect the cost of producing the same resultant wrench.

\paragraph{Weight transfer.}
We used a separate excerpt of \emph{Drippin Flavor} starting at reference frame 2760. Before each transfer, we varied the horizontal CoM target relative to the trajectory obtained without anticipatory transfer. The multiplier ramped from one to its test value between 350 and 200\,ms before the event, remained there until 50\,ms before the event and returned to one at onset. The other corrections were fixed. In a separate fit with no discrete corrections, we varied only whether the initial trajectory included anticipatory transfer.

\paragraph{Reference corrections.}
For each dance we compared the full plan with two ablations at fixed feedback gains. One removed all discrete corrections and the other removed only the contact overrides. For \emph{In Da Party} we tested all subsets of seven corrections. Among the feasible subsets of minimum size, we chose the one with the smallest horizontal base error for paired disturbance tests against the full plan. We matched the initial state, continuous reference, MPC policy, gains and disturbance in each pair. For \emph{Retro Dancing in the Rain}, we compared the standard plan with three jump variants and evaluated combinations of timing, posture and contact adjustments in the single-leg preparation.

\subsection{Disturbances and parameter variations}\label{sec:perturb}
At each of 14 instants in four dances (Table~\ref{tab:grid}), we applied disturbances of three magnitudes along the four world directions $\pm x,\pm y$. We considered two types of disturbance, giving 168 trials per type. A velocity step changed the horizontal base velocity instantaneously by 0.10, 0.30 or 0.55\,m/s. A rectangular force pulse acted at the torso mass center for 20\,ms. For the 29.864\,kg robot, matching the impulse per unit mass to the three velocity increments required forces of approximately 149, 448 and 821\,N. The pulse can also impart angular momentum, and the ground reaction contributes to the net impulse. We therefore report the two sets of trials separately.

We varied the sliding coefficient on the floor and all four sole blocks, checking the effective coefficient at simulated contacts. In a separate experiment, we delayed motor torques by 2, 6 or 10\,ms (one, three or five control intervals), including during the terminal hold. The first torque command was applied throughout the initial delay. State observations remained current. Both tests share a nominal run at friction 0.8 and zero delay. Appendix~\ref{app:data} describes a separate test of observation noise.

\subsection{Directional concordance}\label{sec:concordance}
For a velocity change $\Delta v$ at sample $k$, the margin immediately after the perturbation is
\begin{equation}
 M=\min_u\{B_k(u)-u^\top[c+\beta_k(\dot c+\Delta v)-o]\},
\end{equation}
where $o$ is filtered stance drift. We compare successful and failed directions only within the same clip, onset and magnitude. Concordance is one if the successful direction has the larger margin, one half for a tie and zero otherwise. With $n_+$ successes and $n_-$ failures a stratum supplies $n_+n_-$ pairs. Pairs that share a direction are dependent. We exclude the 20\,ms force pulses from this analysis because the impulse has yet to act at onset.

The instantaneous score uses the current support hull and $\beta=\sqrt{0.65/g}$.

The first predictive margin propagates the planned supports at the same 0.65\,m height, with zero vertical acceleration in stance. Two further variants successively include the planned height and vertical acceleration, then the reference momentum rate. All use the same drift correction and 32 directions. CoM position alone ties every velocity direction.

\section{Results}\label{sec:results}
\subsection{Nominal performance and contact fidelity}\label{sec:performance}

All nine selected plans finished and settled over a combined 138.44\,s of dance (69,229 sampled states). The smallest base height was 0.487\,m and the largest tilt was $38.35^\circ$. Actual joint excursions beyond model limits ranged from $1.24^\circ$ to $6.58^\circ$. Figures~\ref{fig:frames} and~\ref{fig:additional-dances} (Appendix~\ref{app:dance-sequences}) show all nine sequences in Table~\ref{tab:clips}.

The two lowest joint RMS errors occurred in \emph{Get Griddy} (0.0696\,rad) and \emph{I Like to Move It} (0.0837\,rad). Despite using no discrete corrections, the two plans already differed from their input support labels in 23.6\% and 0.8\% of foot samples, respectively. The discrepancy between input and measured support reached 34.9\% for the more accurate joint trajectory and 8.7\% for the other.

\begin{table}[ht]
\centering\small
\caption{Tracking and support over the nine nominal dances. $E$ is the 21-joint RMS error in radians. The three discrepancy columns give percentages from (\ref{eq:codes}). Blocks count nonzero entries over available 0.2\,s intervals. The standard Retro plan is used here.}
\label{tab:clips}
\begin{tabular*}{\linewidth}{@{\extracolsep{\fill}}lrrrrrr@{}}
\toprule
Clip & Time (s)& $E$ & $D(0,c)$ & $D(0,f)$ & $D(c,f)$ & Blocks\\
\midrule
Jazz Hands &12.558&.1105&2.0&14.2&12.7&14/63\\
Drippin Flavor &45.232&.0921&2.5&9.8&8.0&66/227\\
Jiggle Jiggle &10.682&.1390&4.7&30.5&27.3&0/54\\
Retro Dancing in the Rain &6.882&.1506&18.3&30.5&24.5&21/35\\
\midrule
Forget Me Not &10.982&.1173&8.7&21.3&14.4&9/55\\
Fright Funk &9.958&.1380&10.2&30.4&22.7&16/50\\
\midrule
Get Griddy &7.848&.0696&23.6&34.9&12.0&0/40\\
I Like to Move It &14.990&.0837&0.8&8.7&8.0&0/75\\
In Da Party &19.308&.1004&3.5&13.4&10.1&7/97\\
\bottomrule
\end{tabular*}
\end{table}

Torque replay reproduced all nine nominal trajectories within the tolerance specified in Section~\ref{sec:audit}. Of 138,458 foot samples, 17,746 (12.8\%) disagreed with the controller code. Of the 23,732 samples assigned to forefoot support, the measured load exceeded the threshold at the forefoot alone in 20,305 (85.6\%), at both blocks in 2,131, at neither block in 1,243 and at the heel alone in 53. Changing $\eta$ to 10 or 20\,N gave respective forefoot agreement rates of 84.8\% and 86.4\%. These pooled fractions weight long clips more heavily. They allow the opposite foot to carry load and cannot establish stationary edge contact.

\begin{figure}[ht]
\centering
\includegraphics[width=.94\linewidth]{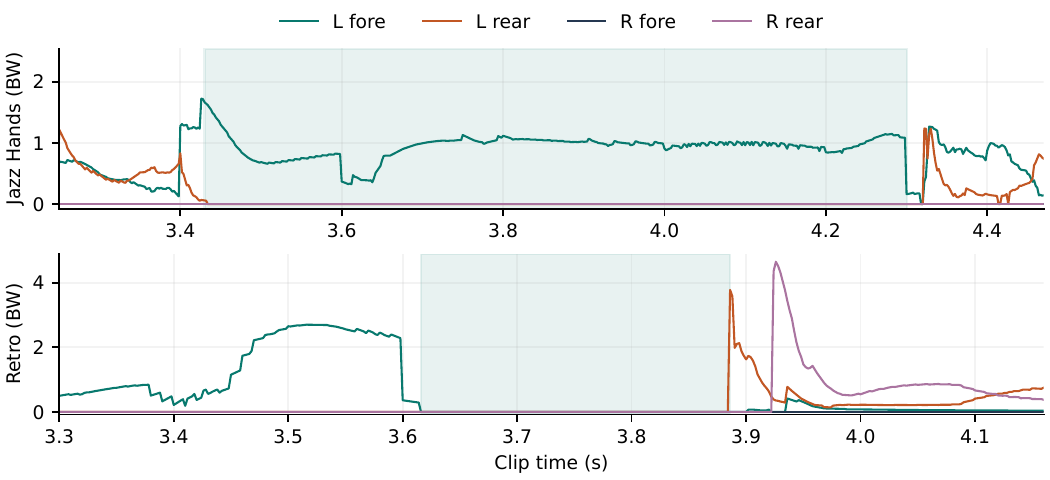}
\caption{Vertical ground reactions from torque replay, in units of body weight (BW). Shading marks the Jazz contact intervention and the verified Retro flight. In Jazz, the load remains almost entirely on the left forefoot. In Retro the right foot joins the landing shortly after the left.}
\label{fig:forces}
\end{figure}

\subsection{Effect of admissible force locations on a forefoot turn}\label{sec:turn}

Before the contact intervention in \emph{Jazz Hands}, all trajectories agreed within $10^{-8}$. Only the two-endpoint model sustained exclusive forefoot loading for 866\,ms of the 870\,ms window and allowed the robot to finish the dance and settle (Table~\ref{tab:wrench}).

\begin{table}[ht]
\centering\small
\caption{Jazz with fixed edge kinematics. Duration and yaw refer to the observed part of the turn. The robot completed the dance and settled only with the two-endpoint model. The lower corner and fixed corner 3 gave identical trajectories and are shown once.}
\label{tab:wrench}
\begin{tabular*}{\linewidth}{@{\extracolsep{\fill}}lrrrr@{}}
\toprule
Allowed force vertices & Samples & Front only (ms) & Yaw ($^\circ$) & End time (s)\\
\midrule
Both front endpoints &435/435&866&289.7&12.558\\
All four corners &418/435&316&186.3&4.264\\
Lower corner or fixed 3 ($+y$)&435/435&848&328.7&5.550\\
Fixed front corner 2 ($-y$)&414/435&724&336.7&4.256\\
\bottomrule
\end{tabular*}
\end{table}

\begin{figure}[ht]
\centering
\includegraphics[width=\linewidth]{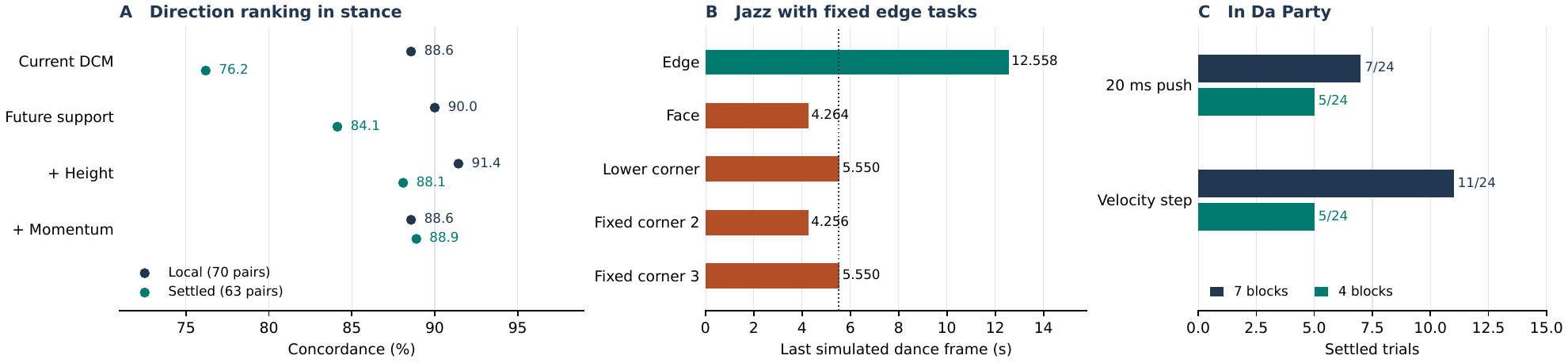}
\caption{\textbf{A} Directional concordance within a clip, onset and velocity-step magnitude in stance. Height and momentum enter successively. \textbf{B} Last simulated frame with identical edge motion tasks. The dotted line marks 5.50\,s. Only the edge finished and settled. The lower corner and corner 3 coincide. \textbf{C} Settled Party trials with seven and four fixed correction blocks. Pushes and velocity steps are separate tests.}
\label{fig:evidence}
\end{figure}

The four-corner solution allocated 45.25\% of its predicted left normal load to the rear edge over the observed part of the turn. The simulated rear block exceeded 15\,N for 412\,ms, compared with 4\,ms for the edge model. Selecting the lower front corner permitted $328.7^\circ$ of rotation but precluded redistribution of the load across the width of the foot. The robot remained upright at 5.50\,s but the simulation terminated at 5.55\,s. At 5.498\,s the relative DCM error was 566.0\,mm for the lower corner and 12.4\,mm for the two endpoints. Extending the original observation horizon through the full clip was an exploratory check (Figure~\ref{fig:evidence}B). A separate comparison varied both the force locations and stance tasks (Appendix~\ref{app:data}).

\subsection{Future support and balance recovery}\label{sec:prediction}
\subsubsection{Phase dependence of local recovery}
In \emph{Jazz Hands}, the robot recovered locally after 18 of the 48 velocity steps. At each of the four disturbance times we also evaluated the nominal state as an undisturbed control (Table~\ref{tab:pulse}).

\begin{table}[ht]
\centering\small
\caption{Local recovery in Jazz Hands. Entries give the number of recoveries over the number of trials. The first two rows group all runs by margin sign. The lower rows regroup the same trials by magnitude after excluding the four undisturbed controls.}
\label{tab:pulse}
\begin{tabular*}{.94\linewidth}{@{\extracolsep{\fill}}lrrrrr@{}}
\toprule
Start time & 2.0 s & 3.1 s & 3.7 s & 6.0 s & Total\\
\midrule
$m_k\ge0$ & 8/10 & 0/3 & 2/3 & 11/11 & 21/27\\
$m_k<0$ & 0/3 & 1/10 & 0/10 & 0/2 & 1/25\\
\midrule
$|\Delta v|=0.10$ m/s &4/4&0/4&1/4&4/4&9/16\\
$|\Delta v|=0.30$ m/s &3/4&0/4&0/4&4/4&7/16\\
$|\Delta v|=0.55$ m/s &0/4&0/4&0/4&2/4&2/16\\
All perturbed trials &7/12&0/12&1/12&10/12&18/48\\
\bottomrule
\end{tabular*}
\end{table}

At 0.10\,m/s the robot recovered in all four directions at 2.0 and 6.0\,s, but in none at 3.1\,s, just before the turn. The only recovery from a negative margin in this comparison occurred in the unperturbed motion at 3.1\,s ($-5.32$\,mm). At the same instant three nonnegative-margin perturbations failed. Pooling these observations would partly credit a predictor for identifying favorable phases rather than favorable directions.

\subsubsection{Prediction of local recovery and eventual settling}
The comparison across all four dances includes the 48 perturbed trials in \emph{Jazz Hands}. Of the 168 velocity steps, 144 occurred during planned stance. Table~\ref{tab:rank} compares the predictors for these trials. Replacing the sampled instantaneous test by signed Euclidean distance to the support hull left its scores unchanged.

\begin{table}[ht]
\centering\small
\caption{Concordance on 144 velocity steps during planned stance (Figure~\ref{fig:evidence}A). Of 36 strata, 19 contained both local outcomes and 18 both settling outcomes. The last column weights each mixed settling stratum equally.}
\label{tab:rank}
\begin{tabular*}{\linewidth}{@{\extracolsep{\fill}}lrrr@{}}
\toprule
Score & Local recovery & Settling & Mean by stratum\\
\midrule
Current CoM projection &35/70&31.5/63&50.0\%\\
Instantaneous DCM &62/70&48/63&73.6\%\\
Future support, constant height &63/70&53/63&82.4\%\\
Future support and variable height &64/70&55.5/63&86.8\%\\
Also include angular momentum rate &62/70&56/63&88.4\%\\
\bottomrule
\end{tabular*}
\end{table}

Among stance trials, the full model correctly ranked eight more pairs than the instantaneous margin for settling. The two models tied for local recovery. Of the 18 strata containing both outcomes, concordance increased in eight, was unchanged in eight and decreased in two. Including angular momentum rate increased settling concordance by only half a pair relative to the variable-height model and reduced local concordance by two pairs.

At the two disturbance times within planned flight in \emph{Retro Dancing in the Rain} (24 trials), an instantaneous support hull was undefined. All three predictors incorporating future support correctly ordered 22 of 23 pairs for local recovery and all 20 pairs for settling. The sign of the margin alone was insufficient to classify individual outcomes. Across all 168 velocity changes, the robot settled in 20 of 107 trials with a negative margin and failed to settle in 30 of 61 trials with a nonnegative margin.

\subsubsection{Anticipatory weight transfer before heel lift}

In the \emph{Drippin Flavor} excerpt, increasing the transfer amplitude had different effects at the two transitions. At frame 3130, the margins for multipliers $0,0.5,1,1.5$ were $19.7,21.5,23.3,25.2$\,mm. At frame 3446 they were $7.8,21.1,18.3,3.2$\,mm. At the second transition, multipliers of zero and one each yielded 220\,ms of exclusive left forefoot support in the next 300\,ms. At the first transition the left heel remained unloaded and the left forefoot loaded for all 300\,ms, but the right foot also carried load for 150\,ms at every multiplier. The largest multiplier left a DCM error of 0.338\,m after 1.2\,s.

In the separate comparison without discrete corrections, we evaluated the plans 100\,ms before frame 3446. Including the initial transfer shifted the horizontal reference by $(52,28)$\,mm and raised the preliminary margin from $-7.94$ to $30.28$\,mm. After fitting, the margins were $31.06$ and $32.65$\,mm without and with the initial transfer, respectively. Thus the trajectory optimization compensated for much of the initial difference. The runs without and with the initial transfer ended at 4.402 and 4.424\,s into the excerpt, respectively, before the second transfer. The margins at that transfer therefore describe the plans alone.

\subsection{Effects of local corrections and retiming}\label{sec:changes}
\subsubsection{Number and timing of corrections}

The nine plans contained corrections in 133 of 696 intervals. With the MPC and WBC active throughout, the robot settled in three dances when we removed all discrete corrections, in four when we removed only the contact overrides, and in all nine with the full plans. Five motions required the full combination among these alternatives (\emph{Jazz Hands}, \emph{Drippin Flavor}, \emph{Retro Dancing in the Rain}, \emph{Forget Me Not} and \emph{Fright Funk}). In \emph{Drippin Flavor}, the corresponding durations were 17.066, 27.322 and 45.232\,s.

\begin{table}[ht]
\centering\small
\caption{Exhaustive subsets of seven fixed corrections in \emph{In Da Party}. Subsets sharing a trajectory that fails before their first difference have the same outcome. The criterion includes the terminal hold and joint limits on speed and excursion.}
\label{tab:subset}
\begin{tabular*}{.92\linewidth}{@{\extracolsep{\fill}}lrrrrrrrr@{}}
\toprule
Blocks retained&0&1&2&3&4&5&6&7\\
\midrule
Subsets&1&7&21&35&35&21&7&1\\
Feasible&0&0&0&0&7&10&5&1\\
\bottomrule
\end{tabular*}
\end{table}

For \emph{In Da Party}, Table~\ref{tab:subset} establishes $b^*=4$ in (\ref{eq:edits}). All 23 feasible subsets included the block at 2.8\,s. No other block was common to all of them. The four-block solution with the smallest horizontal base error retained 2.8, 4.8, 5.8 and 6.0\,s. Compared with all seven blocks, horizontal RMS error decreased from 39.0 to 37.7\,mm while joint RMS error increased from 0.1004 to 0.1063\,rad.

A second feasible plan retained the intervals starting at 2.8, 5.6, 5.8 and 6.0\,s. It settled with a final hold speed of 0.0002\,m/s. Restoring only the 4.8\,s correction led to a base height of 0.298\,m at 9.828\,s and early termination. The same 4.8\,s correction belonged to the successful low-error solution above. Thus feasibility is nonmonotone in the set of retained corrections.

\subsubsection{Single-leg takeoff and landing at fixed dance duration}\label{sec:jump}
\begin{figure}[ht]
\centering
\begin{tikzpicture}
\node[inner sep=0,anchor=south west] (panel) at (0,0) {\includegraphics[width=.82\linewidth]{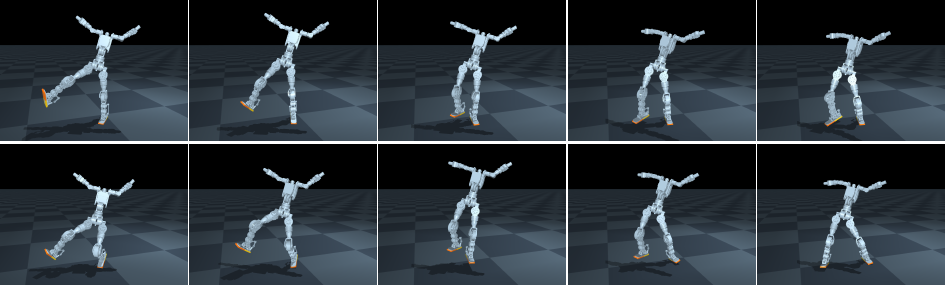}};
\foreach \pos/\variant in {.75/Standard,.25/Single-leg}{
\node[anchor=east,font=\small\bfseries,text=ink] at ($(panel.south west)!\pos!(panel.north west)$) {\variant};
}
\end{tikzpicture}
\caption{\emph{Retro Dancing in the Rain} at 3.50, 3.61, 3.75, 3.89 and 4.02\,s. Both rows use the same camera trajectory. At 3.75\,s the left forefoot carries 86.78\,N in the standard plan. All four sole blocks are unloaded in the single-leg variant. Sole colors indicate geometry. Figure~\ref{fig:forces} reports the loads for the single-leg variant.}
\label{fig:jumpcompare}
\end{figure}

The standard plan for \emph{Retro Dancing in the Rain} finished and settled, yet its longest flight lasted only 64\,ms. Figure~\ref{fig:jumpcompare} contrasts this plan with the single-leg preparation.

In the robot reference for \emph{Retro Dancing in the Rain}, the bilateral swing annotation spans 73 intervals at 120\,Hz (608.3\,ms).

\begin{figure}[ht]
\centering
\includegraphics[width=.96\linewidth]{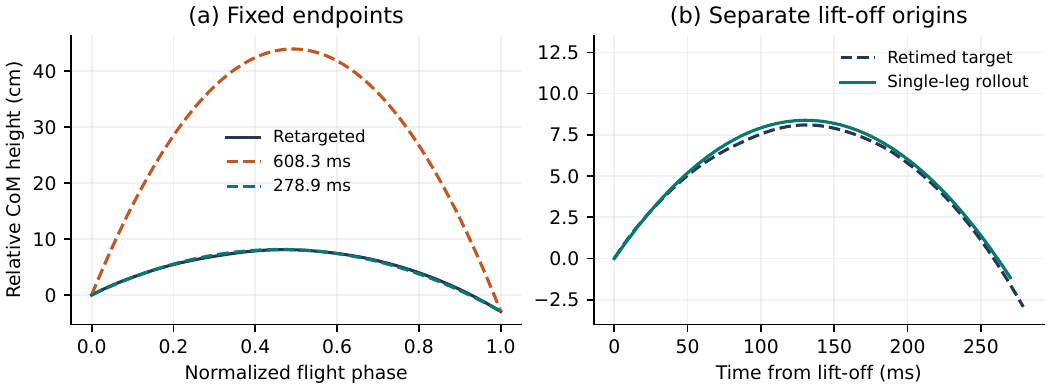}
\caption{Choosing a flight duration. (a) The fitted parabola nearly coincides with the input at equal phase. (b) The retimed target and measured trajectory are aligned to their own takeoff positions and times. Their different landing heights remain visible.}
\label{fig:fit}
\end{figure}

At this duration, the fixed endpoints require 2.936\,m/s at takeoff and a 43.93\,cm rise. The height RMS residual is 26.00\,cm. The fitted duration is 278.86\,ms with a 1.28\,mm residual (Figure~\ref{fig:fit}). This optimum concerns a single vertical curve at equal phase. It does not account for the work needed to launch the body.

\begin{table}[ht]
\centering\small
\caption{Retro variants. Flight is the longest run with positive sole clearance and no ground contact between 3.2 and 4.2\,s. Joint RMS errors use the same 3.400--4.010\,s clock window and nearest input frame. Angles are in degrees.}
\label{tab:jump}
\begin{tabular*}{\linewidth}{@{\extracolsep{\fill}}lrrrrrr@{}}
\toprule
Preparation & Flight (ms)& Rise (cm)& All 21 & Arms & Right leg & Left leg\\
\midrule
Standard &64&0.15&13.50&1.95&16.39&18.71\\
Intermediate &200&4.17&19.15&8.89&14.25&30.76\\
Two-foot high jump &620&44.93&54.96&83.38&23.27&27.54\\
Single-leg takeoff &270&8.38&18.17&1.77&13.89&30.77\\
\bottomrule
\end{tabular*}
\end{table}

With single-leg preparation the left forefoot delivered all foot-ground vertical impulse in the last 100\,ms before lift-off. Both feet cleared the ground for 135 consecutive samples from 3.616 to 3.886\,s. The left foot landed first. The input scheduled right support at 4.517\,s, but a correction enabled it at 3.890\,s. The total right-foot load exceeded 15\,N at 3.924\,s, 34\,ms after that correction. The largest joint deviations occurred in the left leg. The landing force peaked at 5.00 body weights and simulated penetration reached 14.3\,mm on landing.

Extending the intermediate flight schedule alone left measured flight at 200\,ms. With the extended schedule and posture adjustments, the simulation terminated at 4.81\,s. Adding the contact and CoM corrections to the extended schedule without the posture adjustments yielded 284\,ms of flight with a peak joint excursion of $7.69^\circ$. Removing arm and waist restoration from the complete variant led to termination at 5.08\,s. The combined plan yielded settling with a $5.93^\circ$ peak excursion.

\subsection{Sensitivity to disturbances and model assumptions}\label{sec:robust}

\paragraph{Force pulses and velocity steps.}
For each disturbance magnitude, 56 trials contributed to the settling counts in Table~\ref{tab:grid}. As magnitude increased, settling fell from 23 to 8 to 2 trials for pushes and from 25 to 18 to 8 for velocity steps.

\begin{table}[ht]
\centering\small
\caption{Onsets in seconds and full-clip settling counts. Each onset supplies four directions and three magnitudes per input type. The two modes of perturbation are evaluated separately.}
\label{tab:grid}
\begin{tabular*}{\linewidth}{@{\extracolsep{\fill}}llrr@{}}
\toprule
Motion & Onsets & 20\,ms push & Velocity step\\
\midrule
Jazz & 2.000, 3.100, 3.700, 6.000 &9/48&11/48\\
Drippin &25.984, 26.134, 28.616, 28.766 &8/48&9/48\\
Retro single-leg &3.516, 3.666, 3.786, 3.936 &9/48&20/48\\
Party seven-block &4.800, 6.000 &7/24&11/24\\
\bottomrule
\end{tabular*}
\end{table}

Of the 71 local recoveries after velocity steps and 50 after pushes, 21 and 17, respectively, ended without settling. In \emph{Retro Dancing in the Rain}, 42 of 48 pushes allowed observation of the full event window. The robot met the jump criterion in 36 trials and also settled in nine. All 48 velocity steps allowed full observation, with 44 qualifying jumps, 19 followed by settling. One further trial ended in settling despite missing the jump. The four push onsets yielded 7, 7, 10 and 12 qualifying jumps in 12 trials each. The last onset followed nominal touchdown and provides no evidence about takeoff.

\paragraph{Balance after removal of nominally redundant corrections.}

Removing the corrections at 5.6, 6.6 and 6.8\,s in \emph{In Da Party} increased the number of support switches from six to ten. Agreement with input support labels fell from 86.6\% to 83.5\% over the dance but rose from 66.55\% to 67.60\% in the event window.

\begin{table}[ht]
\centering\small
\caption{Paired settling outcomes for Party (Figure~\ref{fig:evidence}C). Within a row each pair shares the onset, direction, magnitude and input type.}
\label{tab:pair}
\begin{tabular*}{.96\linewidth}{@{\extracolsep{\fill}}lrrrr@{}}
\toprule
Input & Both settled & Seven only & Four only & Neither\\
\midrule
20\,ms torso push &5&2&0&17\\
Velocity step &5&6&0&13\\
\bottomrule
\end{tabular*}
\end{table}

In eight pairs only the seven-block plan yielded settling (Table~\ref{tab:pair}). In seven of these the four-block plan allowed local recovery before termination at 8.058--10.054\,s. At 4.8\,s a 0.10\,m/s step along $-x$ reduced both margins from 84.52 to 74.44\,mm. Both motions recovered locally, but the four-block execution ended at 10.054\,s. A 0.30\,m/s step along $-y$ produced the same qualitative outcome.

Both nominal trajectories had a minimum margin of $-97.55$\,mm. With fewer corrections the fifth percentile fell from $20.64$ to $-3.35$\,mm and time below zero increased from 2.33\% to 5.19\%.

\paragraph{Friction and torque delay.}
Only one dance ended in a stable stance at a friction coefficient of 0.6 and two with a 2\,ms torque delay (Table~\ref{tab:plant}). None did at a friction coefficient of 0.4 or a delay of 10\,ms.

\begin{table}[ht]
\centering\small
\caption{One factor varied per run. A check mark denotes completion and settling. Other cells give the last simulated dance time in seconds. Each cell represents one deterministic condition.}
\label{tab:plant}
\begin{tabular*}{\linewidth}{@{\extracolsep{\fill}}lrrrrrr@{}}
\toprule
Motion & Nominal & $\mu=0.6$ & $\mu=0.4$ & 2\,ms & 6\,ms & 10\,ms\\
\midrule
Jazz & $\checkmark$ &4.42&4.12&5.97&5.19&4.88\\
Drippin & $\checkmark$ &18.33&16.87&$\checkmark$&$\checkmark$&29.07\\
Retro single-leg & $\checkmark$ &3.42&2.61&3.39&3.37&4.02\\
Party seven-block & $\checkmark$ &$\checkmark$&5.40&$\checkmark$&9.88&6.70\\
\midrule
Settled &4/4&1/4&0/4&2/4&1/4&0/4\\
\bottomrule
\end{tabular*}
\end{table}

At a friction coefficient of 0.6, the foot turned $300.2^\circ$ in \emph{Jazz Hands}, but exclusive left forefoot loading fell from 866 to 742\,ms. The bounding-box diagonal increased from 112.7 to 185.7\,mm and reflects movement of the rotation center as well as slip. A 2\,ms delay preserved 864\,ms of exclusive loading, yet the dance ended at 5.97\,s. With a 10\,ms delay, \emph{Retro Dancing in the Rain} ended at 4.020\,s. A separate replay showed 214\,ms of flight before termination. We excluded this truncated window from event scoring.

\clearpage
\subsection{Event Preservation and Balance Recovery under External Disturbances}\label{sec:recovery-cases}
Two retrospective case studies examine what the robot can retain when the prescribed movement conflicts with balance. They use distinct recovery controllers and force profiles. We exclude these trials from the aggregate results for the fixed controller in Section~\ref{sec:robust}.

\paragraph{Case 1. Single-leg jump in \emph{Retro Dancing in the Rain}.}
A horizontal torso force acted for 20\,ms at $-0.695^\circ$ from world $+x$, beginning at 3.516\,s, 100\,ms before nominal takeoff. We tested the single-leg plan of Section~\ref{sec:jump} at two impulses per unit mass $J/m$, with and without recovery. When enabled, recovery began at the first MPC update at least 18\,ms after the horizontal CoM velocity deviated from the nominal trajectory by more than 0.035\,m/s. We paused simulation to search from the current state for a 380\,ms correction to the leg commands before resuming the dance controller. Each offline search took approximately 5\,s of computation.

\begin{figure}[ht]
\centering
\includegraphics[width=\linewidth]{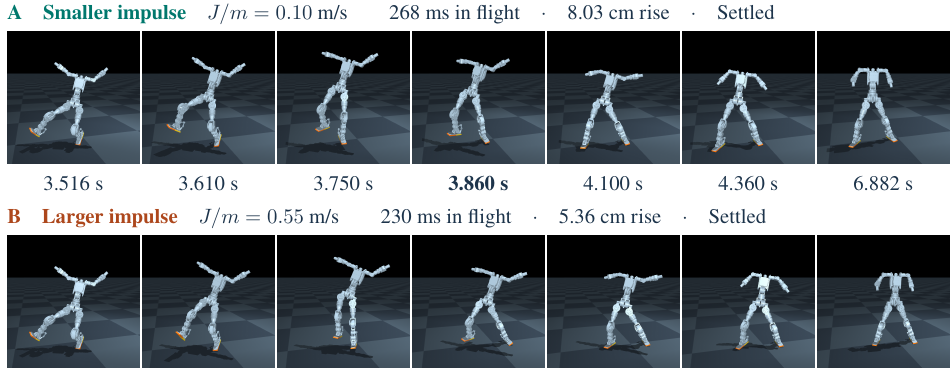}
\caption{Single-leg jump with recovery under two pre-takeoff impulses. Each column shows the same time and viewpoint in both executions. At 3.860\,s both feet are airborne in A. In B the left heel and forefoot already carry 719 and 449\,N, respectively. The last column shows the final dance frame before the 1\,s hold.}
\label{fig:jump-push}
\end{figure}

At $J/m=0.10$\,m/s, recovery preserved the jump, with 268\,ms of flight and an 8.03\,cm rise (Figure~\ref{fig:jump-push}A). At $0.55$\,m/s the robot again took off from the left foot and landed on it first, but lifted off 6\,ms earlier and landed 44\,ms earlier than under the smaller impulse. Flight shortened to 230\,ms and the rise fell to 5.36\,cm (Figure~\ref{fig:jump-push}B). Both executions ended in stable stance, with peak joint excursions beyond the nominal limits of $6.71^\circ$ and $4.73^\circ$, respectively.

Under the same larger impulse without recovery, the robot met the jump targets with 274\,ms of flight and a 9.12\,cm rise, but fell at 4.366\,s (Table~\ref{tab:jump-push}). Earlier touchdown allowed the robot to exert ground forces sooner. Recovery also changed push-off and posture in flight, so the comparison cannot isolate the effect of touchdown time.

\begin{table}[!ht]
\centering\small
\caption{All trials retained left-foot takeoff and left-foot-first landing. The jump target also requires 260--300\,ms of flight and an 8--12\,cm rise. Settling requires a 1\,s hold and no non-foot contacts.}
\label{tab:jump-push}
\begin{tabular*}{\linewidth}{@{\extracolsep{\fill}}rcrrrrcc@{}}
\toprule
$J/m$ (m/s)& Recovery & Lift-off (s)& Landing (s)& Flight (ms)& Rise (cm)& Jump target & Settled\\
\midrule
0.10 & Off &3.616&3.886&270&8.59&Yes&Yes\\
0.10 & On  &3.618&3.886&268&8.03&Yes&Yes\\
\midrule
0.55 & Off &3.616&3.890&274&9.12&Yes&No\\
0.55 & On  &3.612&3.842&230&5.36&No&Yes\\
\bottomrule
\end{tabular*}
\end{table}

\clearpage
\paragraph{Case 2. Forefoot rotation in \emph{Jazz Hands}.}
We applied a sustained horizontal push to the torso. We kept the direction sequence and the simulated pusher speed (0.5\,m/s) fixed and varied the force scale. An anticipatory controller used the estimated force and the upcoming reference rotation to initiate recovery. The intervention required an estimated horizontal force above 4\,N for 110\,ms, a peak reference yaw rate of at least 3\,rad/s within the next 1.6\,s and sufficient estimated support to redirect a swing foot or initiate a weight transfer. The applied force varied with the motion of the robot. The turn trials required compliance with joint position and speed limits, stable stance before and after the dance and, following intervention, a return to tracking at least 200\,ms before the end. We measured the maximum net clockwise change in unwrapped pelvis yaw relative to 3.00\,s over the interval ending at 4.80\,s. This measure describes pelvis orientation, whereas Table~\ref{tab:wrench} reports the yaw range of the supporting foot.

\begin{figure}[ht]
\centering
\includegraphics[width=\linewidth]{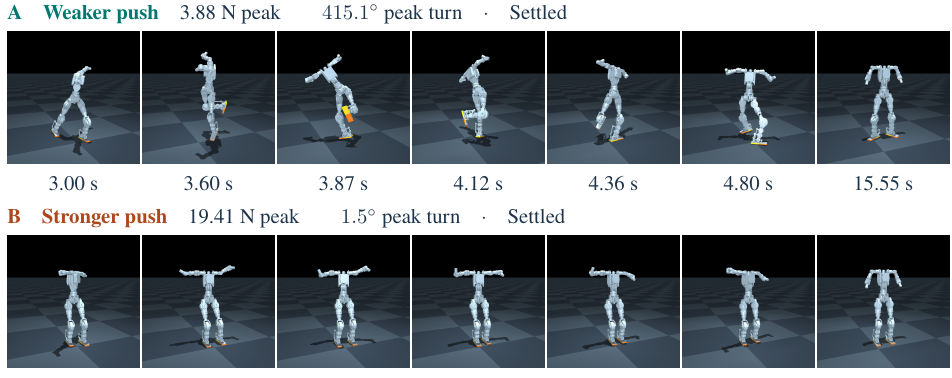}
\caption{Forefoot rotation and anticipatory recovery in \emph{Jazz Hands}. Columns align the two executions on the dance clock. The camera follows the base with a fixed world orientation. Peak forces refer to the interval from dance onset through 4.80\,s. At 4.36\,s the left foot supports the robot in A and the right foot supports it in B. The last column shows stance after the dance.}
\label{fig:turn-push}
\end{figure}

With a peak force of 3.88\,N, the robot turned through $415.1^\circ$ against a fitted pelvis yaw reference of $413.7^\circ$ (Figure~\ref{fig:turn-push}A). With a peak force of 19.41\,N, recovery began at 2.130\,s, before the turn. The controller alternated support to restore balance. Peak clockwise rotation was only $1.5^\circ$ (Figure~\ref{fig:turn-push}B). Once the robot regained double support and the reference allowed a return to the dance, the controller gradually restored the postural tasks. The blending weight on the leg reference exceeded 99\% at 5.708\,s. The robot continued on the original clock from its new position and heading, without repeating the omitted turn. Both executions ended in stable stance.

The trigger uses estimated force, whereas the reported peaks are applied forces. The two successful executions do not define a force threshold for safe recovery. At two intermediate force scales with measured peaks of 3.999 and 4.018\,N, the estimated force triggered intervention at 2.820 and 2.440\,s, respectively. Both trials terminated early, at 4.112 and 3.914\,s, respectively.

The jump controller adjusted flight duration within a prescribed contact sequence. The turn controller could replace the entire event with recovery steps. Neither controller chose autonomously between these responses, and the stronger push does not establish that cancelling the turn was necessary.

\clearpage
\section{Discussion}\label{sec:discussion}
\subsection{Contact fidelity and postural accuracy}

Averaging joint errors obscures which parts of a movement changed. In the single-leg jump, RMS error relative to the input increased by $12.06^\circ$ at the takeoff leg compared with the standard plan, while arm error decreased by $0.18^\circ$ (Table~\ref{tab:jump}). Ranking the plans by whole-body error would favor the standard plan with barely any flight. Ranking them by agreement with the annotated flight duration alone would favor the two-foot jump, which changed both the takeoff and the arm motion.

Even a correct forefoot label leaves the pressure distribution across the foot unknown. For a world-aligned edge at fixed normal load and zero longitudinal force, shifting load toward one endpoint reduces the available yaw moment (Section~\ref{sec:wrenches}). The two-endpoint model permits redistribution along the edge and can also reduce the quadratic force penalty by sharing the load.

\subsection{The time horizon of balance recovery}

Ranking directions within a plan differs from ranking plans for a given disturbance. At 4.8\,s in \emph{In Da Party}, both plans shared the same state and nominal support bounds. The initial margin could not distinguish the plans because it contained no information about the later scheduled corrections. Only one of seven feasible minimum subsets underwent disturbance testing, so we cannot separate the effect of removing three corrections from the choice of which three to remove.

Arresting a turn requires an angular impulse opposing the momentum already acquired. In a separate test we applied a push at 3.868\,s, after $179.89^\circ$ of pelvis rotation, with a 20\,ms rise, a 180\,ms plateau and a 20\,ms decay. Over eight directions spaced $45^\circ$ apart, using the turn criteria of Section~\ref{sec:recovery-cases}, the anticipatory controller and a variant with graded intervention both succeeded in 8/8 trials at 4\,N. At 20\,N the counts were 0/8 and 3/8, respectively, and at 40\,N both were 0/8. Every successful trial retained the full turn. The force profiles differed from those in Section~\ref{sec:recovery-cases}, precluding attribution to timing alone. Stable mid-turn arrest remains an open problem.

\subsection{Scope and limitations}

The concordance counts describe a finite set of directions. Reusing trials across pairs precludes a binomial interpretation. Observations during development informed the event windows and extended evaluation horizons. Generalization to new dances therefore remains uncertain.

The square friction pyramid permits diagonal tangential forces up to $0.55\sqrt{2}$ times normal load, exceeding a circular bound with coefficient 0.6. The friction test alone cannot attribute falls to this discrepancy. The delay tests retained instantaneous state feedback, whereas the noise tests assumed independent errors (Appendix~\ref{app:data}). Neither captures the coupled effects of estimation latency and actuation on hardware. The landing loads and joint excursions further limit the conclusions to simulation.

\section{Conclusion}\label{sec:conclusion}
The robot sustained the forefoot turn by restricting the admissible forces while keeping the motion tasks fixed. In the jump, local retiming and changes to leg posture preserved single-leg takeoff and landing. In both cases, evaluating the movement through the next support transition exposed failures that an assessment at the event alone would miss.

Future support helped rank disturbances by eventual settling. Corrections dispensable in nominal motion still contributed to recovery in the tested plan. How to decide during execution whether to modify an event or replace it with a recovery step remains open.

\clearpage\appendix
\section{Eliminating the endpoint forces}\label{app:edge}
For $r_\pm=(0,\pm b,0)$ the moments are $M_x=b(f_{z+}-f_{z-})$, $M_y=0$ and $M_z=-b(f_{x+}-f_{x-})$.

Therefore
\begin{equation}
 f_{z\pm}=\tfrac12(F_z\pm M_x/b),\qquad
 f_{x\pm}=\tfrac12(F_x\mp M_z/b).
\end{equation}

Nonnegative normal forces give $F_z\ge0$ and $|M_x|\le bF_z$.

The two tangential $x$ constraints yield the coupled yaw bounds in Section~\ref{sec:wrenches}. Tangential $y$ force can be distributed in proportion to normal load whenever $|F_y|\le\mu F_z$.

At zero load all forces vanish. These conditions suffice for the aligned square pyramid. The endpoint and resultant-wrench formulations classified all 10,000 sampled wrenches identically, with 2,315 classified as feasible.

\section{Directional recursion through flight}\label{app:rec}
Write $P_k=p_k+d_k$ and $v_k^c=\dot c_k$.

Semi-implicit integration gives
\begin{align}
 v^c_{k+1}&=v^c_k+h\lambda_k(c_k-P_k),&
 c_{k+1}&=c_k+hv^c_{k+1},\\
 \xi_{k+1}&=(1+h\lambda_k t_k)c_k+t_k v_k^c-h\lambda_k t_kP_k,
 &t_k&=h+\beta_{k+1}.
\end{align}

Multiplying by $a_k$ gives $\xi_k=(1-a_k)P_k+a_k\xi_{k+1}$.

For independently selectable pivots at each supported instant, maximizing a linear projection separates across the two terms. The recursion costs $O(ND)$ for $D$ directions and $N$ frames with bounded vertex count. During flight we set $\lambda_k=0$ and omit the pivot term. Then $v^c$ is constant and $\beta_k=\beta_{k+1}+h$, so $\xi_k=\xi_{k+1}$.

The sampled half-planes give an outer approximation of the reduced feasible set. An edge normal between two sampled directions can impose an additional restriction.

\section{From a retargeted dance to motor torques}\label{app:method}

We denote the three-dimensional CoM by $C=(c^\top,z)^\top$, its velocity by $V=\dot C$ and a fitted reference by the superscript $r$. Unless otherwise specified, distances, times and angles are in metres, seconds and radians.

\subsection{Preparing the reference}
\paragraph{Pose fitting.}
The 120\,Hz input comprises base positions, scalar-first unit quaternions and joint angles in model order, with at least one supporting foot at the final frame. The labels 0, 1, 2 and 3 denote swing, full sole, front edge and rear edge, respectively. Projecting the joints onto their admissible ranges may displace the feet. To recover the original sole poses, we stack the translation and rotation-vector errors of both feet in $e_f$ and restrict the corresponding Jacobian $J_f$ to the six base and twelve leg coordinates. The correction is the solution of
\begin{equation}
 \min_{\delta\in\R^{18}} \norm{D_f(J_f\delta-e_f)}^2+
 \norm{D_q(\delta-\delta^0)}^2 .
\end{equation}

Here $\delta^0$ is the tangent displacement back to the input. The diagonal scales in $D_f$ are 1 for translation and 0.12 for rotation. Those in $D_q$ are 0.15 for base translation, 0.05 for base rotation and 0.018 for leg joints. Each base increment is bounded by $\pm0.05$ and each leg increment by the remaining joint range. We integrate the increment on the configuration manifold for up to five iterations, stopping at $\norm{\delta}<10^{-6}$.

The waist and arms retain their clipped values.

\paragraph{Support and height.}
To distinguish sliding from rotation about a nearly stationary corner, we use the smallest horizontal speed among the four corners of each foot. We first smooth the corner positions with a Gaussian kernel of standard deviation 45\,ms. During double support, the faster foot is released when its minimum speed exceeds 0.5\,m/s and exceeds the other minimum by more than 0.012\,m/s for at least five consecutive samples.

We align successive quaternion signs, smooth the poses at 50\,ms and normalize the quaternions. The initial height target is the CoM height above the lowest sole point. We reduce it by $0.03\max_{b\in\mathrm{stance}}[1-(\theta_{\mathrm{knee},b}/0.7)^2]_+$ to allow knee flexion, with zero reduction in flight, and smooth the result at 125\,ms. A shortened flight remains centered in the annotated interval. For duration $T_f$ and height change $\Delta z$, the takeoff and landing velocities are $\Delta z/T_f+gT_f/2$ and $\Delta z/T_f-gT_f/2$, respectively. Cubic Hermite curves spanning up to 22 samples on either side connect the parabola to stance. The vertical second difference is bounded by $[-8,22]$\,m/s$^2$ in stance and set to $-g$ in flight.

\paragraph{Anticipatory transfer.}
The centroidal momentum matrix and generalized velocity determine the specific angular momentum. For the initial transfer, we smooth its derivative at 70\,ms and scale it by 0.45. Given the horizontal position $\bar c$ smoothed at 100\,ms, we project $\bar c-\ddot{\bar c}/\max(5,\lambda)-d$ onto the active horizontal hull and combine the projection with the vertex mean as in Section~\ref{sec:balance}. The backward recursion starts at the last effective pivot. Forward integration from $c_0^*=\xi_0^*$ gives a CoM trajectory, and the difference between its three-dimensional target and the initial CoM determines the base translation at each sample.

\subsection{Fitting the whole-body trajectory}
We place a knot at every fourth sample, giving a spacing of $\Delta=1/30$\,s. The pose prior is the sign-aligned fitted sequence smoothed at 32\,ms. At each iteration we update the CoM, vertex positions and Jacobians. With $A_i$ mapping generalized velocity to CoM velocity and specific angular momentum, we approximate the centroidal derivative by
\begin{equation}
 d_i^{\rm cen}=\frac{\bar A_i(q_{i+1}\ominus q_i)
 -\bar A_{i-1}(q_i\ominus q_{i-1})}{\Delta^2},\qquad
 \bar A_i=(A_i+A_{i+1})/2 .
\end{equation}

Here $\ominus$ returns a tangent displacement. We hold the midpoint maps fixed during linearization. In stance, we infer the pressure point from the first three and last three components $(a,\dot\ell)$ using
$p=c-[za_{xy}+(\dot\ell_y,-\dot\ell_x)^\top]/\max(g+a_z,2.5)$.

The pressure residual is the displacement from the projection onto the active hull contracted by a factor of 0.4 about its vertex mean. In flight the target is $(a,\dot\ell)=((0,0,-g),0)$.

\begin{center}
\small
\begin{tabular}{@{}p{.48\linewidth}p{.46\linewidth}@{}}
\toprule
Residual in the trajectory fit & Multiplier before squaring\\
\midrule
Base position and rotation & $(8,8,10)$ and $(7,7,5)$\\
Leg angles in model order, per leg & $(2.5,2.5,2,2,1.5,1.5)$\\
Waist and arm angles & 4 per coordinate\\
First pose difference & 6 for translation, 1 otherwise\\
Second pose difference & $(60,60,55)$, 20 for rotation, 8 for joints, all scaled by $(0.033/\Delta)^2$\\
CoM position and horizontal vertex position & $(10,10,40)$ and 5\\
Stance height and horizontal slip per knot & 200 and 550, slip reduced to 137.5 above 2\,rad/s absolute base yaw rate\\
Vertical and horizontal displacement across a contact transition & 280 and 100\\
Pressure projection and flight dynamics & 65 and $(0.7,0.7,0.9,3,3,3)$\\
\bottomrule
\end{tabular}
\end{center}

The target height is zero at active vertices, with 30\,mm clearance at the opposite edge in partial support. During swing with contralateral support, the target is the greater of the relative sole clearance and a 48\,mm half-sine. Vertices below $-2$\,mm receive a height multiplier of 320. A penalty with multiplier 45 directs joints within 0.02\,rad of a limit towards the interior. Increment regularization uses multipliers of 5 for translation and 2 for all other coordinates. Each residual couples at most three adjacent knots, yielding block-banded normal equations. At each of 18 iterations we scale the increment by $\min(0.8,0.22/\max(10^{-6},\norm{\delta q}_\infty))$, integrate on the configuration manifold and project the joints onto their ranges. Cubic spline interpolation restores the 120\,Hz sampling rate, followed by quaternion normalization and a second projection of the joint angles.

To reduce terminal velocity, we append 120 copies of the final pose and reoptimize approximately the last three seconds of motion. After removing this extension, we blend the reoptimized poses into the first solution with weight $10r^3-15r^4+6r^5$, where $r=\clip((t-t_{\rm end}+1.30)/0.75,0,1)$.

We align quaternion signs before blending and retain the fitted contact schedule. The final centroidal reference and directional bounds use the fitted momentum rate without the initial factor of 0.45, with 25\,ms smoothing of CoM velocity and momentum rate. Cubic splines provide poses and velocities at 500\,Hz. Each contact label persists until the next 120\,Hz sample. The online swing target uses a 40\,mm half-sine clearance floor and 40\,ms smoothing.

\subsection{Selection of local reference corrections}
For each interval the correction vector is
\[
 U=(u_x,u_y,u_{{\rm land},x},u_{{\rm land},y},\kappa,u_z,u_{\rm yaw},u_d,u_g).
\]

The first two and sixth entries shift the CoM target. The third and fourth shift the current swing-foot target. The remaining continuous entries adjust yaw rate, stance task weight and DCM landing gain. Each standard correction remains constant for twenty 10\,ms updates or until the end of the dance, whichever occurs first.

\paragraph{Mode selection.}
With planned support, $\kappa=0$ keeps the fitted modes, 1 flattens the supporting feet, 2 requests both soles, 3 or 4 requests only the left or right sole, and 5 restores the input labels. Codes 6 and 7 pair one front edge with the opposite full sole, left edge first and right edge second. Code 8 selects the lowest eligible corner of a supporting foot if it lies below 12\,mm and either $|R_{zy}|>0.055$ for the foot orientation $R$ or the foot uses its front edge. Otherwise it keeps the fitted vertices. Planned bilateral flight disables support overrides.

\paragraph{Selection by closed-loop simulation.}
An initial simulation with zero additional corrections identifies intervals in which the fitted reference is difficult to track. At the start of each search interval, all candidates share the same simulated state, reference time, filtered offsets and held commands. The beam search extends each partial sequence by nine candidates per 0.2\,s interval, including zero and the preceding action. We draw independent Gaussian horizontal CoM and landing offsets with standard deviations of 38 and 72\,mm, respectively, and yaw-rate changes with standard deviation 0.4\,rad/s. Vertical offsets and gain changes are uniform on $[-45,25]$\,mm and $[-0.9,1]$, respectively. We sample $\kappa$ from the multiset $(0,0,0,0,1,1,2,3,4,5,6,7)$ and include a reduced horizontal correction that leaves the contact mode unchanged. For nominal margins below 35\,mm, the last candidate uses mode 8.

We exclude candidates that terminate before the end of the interval. We also exclude any candidate with a base height below 0.34\,m, base quaternion components satisfying $q_x^2+q_y^2>0.26$, joint excursions above 0.13\,rad, joint changes above 0.06\,rad per control interval or forced support during a planned swing above 70\,mm clearance. For each sample of a retained trajectory, let $\Delta C,\Delta V,\Delta\ell,\Delta\theta$ be actual minus fitted CoM position, velocity, specific angular momentum and joint angles. Let $\epsilon$ be the horizontal DCM error with the drift correction but without the block translation, $l$ the nonnegative joint-limit violations, $\phi$ the base tilt, $Q_b,Q_b^r$ the actual and reference unit base quaternions, and $n_s$ the number of feet differing from the fitted mode. With drift-adjusted margin $m'$, the screening cost is
\begin{align*}
 L={}&100\norm{\epsilon}^2+5\norm{\Delta C_{xy}}^2+65\Delta C_z^2
 +14(1-\langle Q_b,Q_b^r\rangle^2)+4\norm{\Delta\theta}^2/21+4\norm{l}^2\\
 &+0.3\norm{\Delta V}^2+16\norm{\Delta\ell}^2+25[0.88-\cos\phi]_+^2
 +35[-m']_+^2+0.065n_s .
\end{align*}

The final sample of the dance carries an additional cost $5\norm{V}^2$.

With $\bar L$ the mean cost over an interval and zero initial cost, the recurrence is
\[ J=0.65J_{\rm prev}+\bar L+0.022\norm{u_{xy}}^2/0.0016
+0.01\norm{u_{\rm land}}^2/0.006+0.01u_{\rm yaw}^2. \]

We rank candidates in ascending order of $J+1.7L_{\rm last}$ and retain at most five partial sequences. To maintain diversity, we exclude a candidate whose terminal feature vector $(\epsilon,0.035V)$ lies within 0.003 of a previously retained vector. After the search interval, we simulate the remainder of the dance and the terminal hold. We repeat this assessment after removing a correction. The reported plans incorporate manual selection of search intervals, repeated searches and subsequent removal of corrections. The search parameters alone therefore do not uniquely determine the plans.

\subsection{Explicit solution of the 100 Hz centroidal MPC}
For the signed state of each horizontal axis in Section~\ref{sec:mpc}, let $g_j^+=\max(0,g+\ddot z_j)$ from the smoothed forecast, $h_p=0.05$\,s and $u_j^p=(\delta a_j,\delta p_j)$.

For the MPC forecast, we smooth the 500\,Hz CoM position, velocity and momentum with a Gaussian kernel ($\sigma=24$\,ms) before differentiating velocity and momentum. Height and normal load are constant within each prediction interval. The landing share $\rho_j$ is zero outside the next stance of the designated swing foot and the reciprocal of the supported foot count inside that stance. Integrating the block model gives
\begin{align*}
 e_c'&=e_c+h_p e_v+\tfrac12 h_p^2\delta a_j,\qquad e_v'=e_v+h_p\delta a_j,\\
 e_\ell'&=e_\ell+g_j^+\big[h_p(e_c-\delta p_j-\rho_j s)
 +\tfrac12 h_p^2 e_v+\tfrac16 h_p^3\delta a_j\big]-h_p z_j\delta a_j .
\end{align*}

For backward elimination we augment the tracking state with a landing shift satisfying $s'=s$.

For $N_p=15$, the cost in terms of the original tracking errors $x_j$ is
\begin{equation}
 \sum_{j=0}^{N_p-1}\big(\norm{x_j}_Q^2+\norm{u_j^p}_R^2\big)
 +5\norm{x_{N_p}}_Q^2+(s/0.045)^2 ,
\end{equation}
where $Q=\mathrm{diag}(0.035^{-2},0.24^{-2},0.075^{-2})$ and $R=\mathrm{diag}(2.5^{-2},0.055^{-2})$.

The backward elimination starts with $P=\mathrm{diag}(5Q,0)$.

At each stage we form
$S=[A\ B]^\top P[A\ B]+\mathrm{diag}(Q,0,R)$ using the augmented dynamics. For intervals 14 through 1, the update is $P=S_{xx}-S_{xu}S_{uu}^{-1}S_{ux}$, with $x$ here including the landing variable. At the first interval we add $0.045^{-2}$ to the landing diagonal. We partition $S$ in the order $(x_0,s,\delta a_0,\delta p_0)$ to obtain $H=S_{yy}$ and $F_q=S_{yx_0}$ in Section~\ref{sec:mpc}.

The bound on the first acceleration correction is $\min(4,\max(0,0.55g_0^+-|a_{\rm ref}|))$.

For support half-planes $n_i^\top p\le b_i$, the CoP bound is the nonnegative part of $\min_i(b_i-n_i^\top p_{\rm ref})/\norm{n_i}_1$, or zero for degenerate support. The landing shift is subject to the conditions in Section~\ref{sec:mpc}. For each active set we fix the bounded components $y_B$ at their signed limits and precompute
\[
 y_F=-H_{FF}^{-1}\big((F_q)_F x_0+H_{FB}y_B\big)
\]
for the free components. At each update, the unconstrained solution is optimal if feasible. Otherwise we select the feasible candidate with the lowest cost. The first signed momentum-rate correction is $g_0^+(e_c-\delta p_0)-z_0\delta a_0$.

This quantity corresponds to $\delta\dot\ell_y$ for the forward axis and $-\delta\dot\ell_x$ for the lateral axis.

Vertical error follows a double integrator with weights $\mathrm{diag}(0.025^{-2},0.2^{-2})$ and input weight 0.25. Yaw momentum error follows a single integrator with state and input weights $0.06^{-2}$ and $0.5^{-2}$. Both scalar problems use the same horizon and terminal multiplier. We apply the first feedback gains with acceleration clipped to $[-\min(g_0^+,4),4]$ and yaw momentum-rate correction clipped to $\pm0.6$.

\subsection{Inverse dynamics and feedback at 500 Hz}\label{app:wbc}
\paragraph{Initial conditions and feedback timing.}
The robot starts at the initial reference pose with zero velocity and zero controller memory. A vertical translation places the lowest corner 1\,mm below the simulated plane. Each control interval $n=0,1,\ldots$ consists of four operations.
\begin{enumerate}
\item The current configuration and velocity, the reference at $nT$ and correction row $\lfloor n/5\rfloor$ of the expanded table determine the active vertices and tracking targets. We evaluate the inertia, bias and passive forces, CoM and momentum maps, foot Jacobians and their derivatives.
\item We average the horizontal displacements of the corners from their planned positions within each supporting foot and then across supporting feet. The filtered displacement follows $o\gets o+(T/0.070)(d_s-o)$, where $d_s$ denotes the mean displacement. We retain $o$ through flight. The position errors are $e_c=C_{xy}-C^r_{xy}-0.7o-u_{xy}$ and $e_z=C_z-C_z^r-u_z$ for the three-dimensional CoM $C$. Velocity and specific momentum errors are actual minus reference.
\item Every fifth interval we evaluate the MPC and compute $s_{\rm cmd}$ from Section~\ref{sec:mpc}. The commands remain constant between updates. In single support we set $\dot s_f=(s_{\rm cmd}-s_f)/0.054$ and integrate $s_f\gets s_f+T\dot s_f$.

In double support $s_f$ resets to zero and in flight it retains its previous value.
\item We solve the QP in Section~\ref{sec:wbc} with qpOASES using the tasks below, recover $\tau=r_{\rm act}$ and advance the plant by $T=0.002$\,s. A solver failure or a linear constraint violation above $10^{-3}$ invalidates the solution. The simulation terminates if the base height falls below 0.30\,m.
\end{enumerate}

\paragraph{Torque limits and numerical solution.}
The simulation model bounds absolute torque at 150\,N\,m for knee flexion, 94\,N\,m for hip pitch, hip roll and waist yaw, 60\,N\,m for hip yaw and both ankle axes, and 12\,N\,m for each shoulder and elbow axis. At each update we initialize a new qpOASES problem with the MPC options, enable equality handling and allow up to 240 working-set recalculations.

\paragraph{Posture and feet.}
For base rotation and joint motion, the target is the reference acceleration plus $K_p(q^r\ominus q)+K_d(v^r-v)$ in tangent coordinates. The yaw acceleration target includes an additional $30u_{\rm yaw}$.

At an active vertex $i$ the acceleration task is
\[
 J_i\dot v+\dot J_i v=-60J_iv-500r_{iz}\hat z+
 60\,\mathbf 1_{\rm fore}\,\omega^r_z\,
 \hat z\times(\sigma_i b R\hat y),
\]
where $\sigma_i=\pm1$ indexes the lateral endpoint, $b=0.035$\,m and $\omega^r_z$ is the reference base yaw-rate component. The last term permits opposite tangential velocities at the two ends of the turning edge.

During single support, the horizontal swing task tracks the sole origin relative to the base. Its Jacobian omits the base translation columns, and the reference position and velocity include $s_f$ and $\dot s_f$, respectively. The vertical task tracks the clearance of the lowest corner. Each swing task has the form $J\dot v=K_p e_{\rm pos}+K_d e_{\rm vel}$, where the errors are desired minus current values. Only the stance tasks include the term $\dot Jv$.

\paragraph{Centroidal tasks.}
Let $m_R$ be robot mass and $E_C=(e_c^\top,e_z)^\top$.

At each WBC update we combine the latest MPC corrections with current state feedback. The least-squares targets below express the pressure residual without division by normal load.
\begin{align*}
 \sum_i f_i/m_R &\simeq \ddot C^r-100E_C-20\Delta V+0.3\delta a+
 \begin{bmatrix}-40\clip(e_c+\beta e_v,-0.06,0.06)\\g\end{bmatrix},\\
 \sum_i(r_i-C)\times f_i/m_R &\simeq \dot\ell^r+0.3\delta\dot\ell-6\Delta\ell,\\
 \sum_i(r_{i,xy}-p^r-o-0.3\delta p_0)f_{iz}&\simeq 0 .
\end{align*}

In flight these rows have no force variables. Floating-base dynamics still couple the limb motions. Joint angles are bounded in reference preparation, while the online hard bounds apply to motor torques and the vertex force pyramid.

Table~\ref{tab:wbc} lists the coefficients of the quadratic objective in Section~\ref{sec:wbc}.

\begin{table}[!ht]
\centering\small
\caption{WBC gains and weights for the main experiments. Each weight multiplies a squared residual in SI units. The local correction $u_d$ scales the stance penalty. The last two rows penalize deviations from zero.}
\label{tab:wbc}
\begin{tabular*}{\linewidth}{@{\extracolsep{\fill}}lrrr@{}}
\toprule
Task & $K_p$ & $K_d$ & Quadratic weight\\
\midrule
Base rotation & 300 & 30 & 50\\
Actuated posture & 450 & 38 & 1\\
Stance vertex & 500 (vertical) & 60 & $120(1+u_d)$\\
Swing horizontal & 400 & 36 & 10\\
Swing clearance & 1000 & 55 & 12\\
CoM specific force &100 &20 &200\\
Specific angular momentum rate & \multicolumn{2}{c}{momentum gain 6} &85\\
CoP residual & -- & -- & 0.01\\
\midrule
Base translational acceleration & -- & -- & 0.01\\
Vertex force & -- & -- & 0.0002\\
\bottomrule
\end{tabular*}
\end{table}

For the terminal hold, we retain the state and filtered offsets, remove the additional corrections and maintain the final reference pose with zero reference velocities and accelerations for 500 further control intervals.

\subsection{Motion-specific reference preparation}\label{app:clips}
Table~\ref{tab:inputs} identifies the inputs to trajectory optimization. Sample indices below refer to the robot references at 120\,Hz.

\begin{table}[!ht]
\centering\small
\caption{BONES-SEED recordings in the order of Table~\ref{tab:clips}. The identifier gives the two codes following the motion name in the dataset. $N$ counts reference samples at 120\,Hz, including both endpoints.}
\label{tab:inputs}
\begin{tabular*}{\linewidth}{@{\extracolsep{\fill}}llr@{}}
\toprule
Motion & Identifier & $N$\\
\midrule
Jazz Hands & 002 / A464 & 1508\\
Drippin Flavor & 005 / A464 & 5429\\
Jiggle Jiggle & 001 / A465 & 1283\\
Retro Dancing in the Rain (R) & 002 / A313 & 827\\
Forget Me Not & 001 / A464 & 1319\\
Fright Funk & 001 / A464 & 1196\\
Get Griddy & 003 / A464 & 943\\
I Like to Move It & 007 / A464 & 1800\\
In Da Party & 001 / A464 & 2318\\
\bottomrule
\end{tabular*}
\end{table}

\subsubsection{Contact annotation}
We applied a five-sample median filter to the lowest point of each sole and measured its height relative to the lower of the two filtered heights. A foot entered support at a relative height of at most 20\,mm and left it above 35\,mm. For a supporting foot, a difference of at most 10\,mm between heel and forefoot heights indicated full support. Otherwise the lower region determined the support mode. We restored the surrounding mode for runs shorter than five samples bounded by that mode, except during uncertain flight. We reviewed intervals in which both filtered heights exceeded 60\,mm above the ground. For \emph{Retro Dancing in the Rain}, we marked both feet as swinging at samples 408 through 480 inclusive, counting from zero. This input annotation precedes any adjustment for dynamic feasibility.

\subsubsection{Single-leg jump preparation}\label{app:jump}
For the single-leg variant of \emph{Retro Dancing in the Rain}, we extended the bilateral swing phase of the optimized 200\,ms jump to frames 432 through 465 inclusive. The blending function
\[
 B(t;t_c,w)=\cos^2\left(\tfrac{\pi}{2}\clip((t-t_c)/w,-1,1)\right)
\]
defines a local change in posture. We first blended the waist and arms towards the input with weight $\min(1,1.65B(t;3.67,0.66))$ and the right leg with 0.0863 times that weight. For each leg we then used three windows centered at 3.45, 3.68 and 3.91\,s with respective half-widths of 0.23, 0.18 and 0.21\,s. Their weighted sum determined the fraction of the input pose restored at each instant. The left coefficients were $(0.0978,0.3053,0.1612)$ and the right coefficients $(-0.1265,-0.0373,-0.0127)$. After each stage we projected the joint angles onto their admissible ranges. We searched over contact modes and three-dimensional CoM offsets at 10\,ms resolution around takeoff and landing. We screened candidates for uninterrupted flight, vertical rise, right-foot clearance and landing velocity before comparing posture errors. The nominal bilateral swing interval ended at sample 466. We requested left support alone at its end and both soles from 3.890\,s. We recomputed the centroidal references, terminal blend and MPC policy with the original WBC gains. The realized takeoff time depended on the ground reactions generated in closed loop.

\section{Additional controls and repeatability}\label{app:data}
\paragraph{Coupling of foot motion and force constraints.}
In a separate comparison for \emph{Jazz Hands}, we changed the stance acceleration tasks together with the admissible force locations. The flat-foot and single-corner simulations terminated at 4.676 and 5.374\,s, respectively. This intervention combines two effects that Table~\ref{tab:wrench} separates by holding the acceleration tasks fixed. We retained the initial 5.50\,s observation horizon as a common reference.

\paragraph{Sensitivity to observation noise.}
At 500\,Hz, including during the terminal hold, we added independent zero-mean Gaussian errors to the feedback state before evaluating kinematics and dynamics. Per-axis standard deviations were 1\,mm and 0.020\,m/s for base translation and velocity, $0.10^\circ$ and 0.010\,rad/s for local orientation and angular velocity, and $0.05^\circ$ and 0.050\,rad/s for joint angle and velocity. These values represent an assumed noise level without hardware calibration. We used ten common random seeds across the nine motions, using the single-leg jump in place of the standard jump and retaining the seven-block plan. The robot settled in 65 of 90 trials overall and in 21 of 40 trials for the four motions in Section~\ref{sec:robust}. None of the ten single-leg jump trials ended in settling.

\paragraph{Timing and repeatability.}
Event times are reported on the robot clock. We measured flight and terminal balance from the 500\,Hz trajectories.

We regenerated all nine nominal references and recomputed the torques on the same machine with the original inputs, correction tables and feedback gains. The regenerated references and MPC coefficients were not bitwise identical to the originals. Each generalized position component agreed with the archived trajectory within $5\times10^{-10}$. Across four dances we repeated 192 velocity steps (24 with the four-block plan). We also repeated 48 pushes in \emph{In Da Party}. All 240 repetitions reproduced the termination and outcome labels. We counted each trial once, including the 48 perturbed \emph{Jazz Hands} trials shared by the two ranking analyses.

\clearpage
\section{Additional dance sequences}\label{app:dance-sequences}
\begin{figure}[htbp]
\centering
\includegraphics[width=\linewidth]{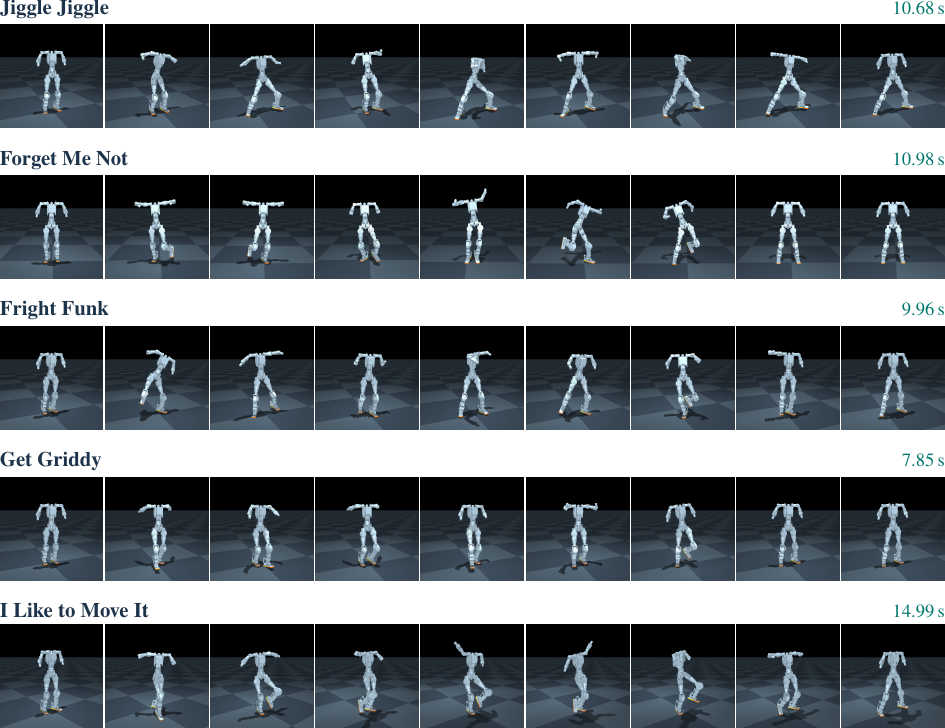}
\caption{Five additional closed-loop simulations. Each row shows the first
and last poses and seven intermediate poses chosen to illustrate changes
in posture. Time advances from left to right at unequal intervals.
Durations refer to the robot motion after time scaling and exclude the
terminal hold. Each clip starts from its own initial state.}
\label{fig:additional-dances}
\end{figure}

Figure~\ref{fig:additional-dances} completes the nine nominal simulations
shown here and in Figure~\ref{fig:frames}. All five clips use motions from
BONES-SEED~\cite{bonesseed} retargeted to YM-E with NVIDIA's SOMA
Retargeter~\cite{somaret}.

The fifth pose occurs at 3.534\,s in \emph{Get Griddy} and at 7.790\,s
in \emph{I Like to Move It}. Corresponding columns therefore indicate
sequence order only. The support statistics in Table~\ref{tab:clips}
include all foot samples between the illustrated poses.

\end{document}